\pdfoutput=1
\documentclass{article}

\usepackage{PRIMEarxiv}
\makeatletter
\renewenvironment{table}
  {\setlength{\abovecaptionskip}{9pt}\setlength{\belowcaptionskip}{0pt}\@float{table}}
  {\end@float}
\makeatother

\usepackage[utf8]{inputenc}
\usepackage[T1]{fontenc}
\usepackage{amssymb}
\usepackage{amsmath}
\usepackage{booktabs}
\usepackage{array}
\usepackage{tabularx}
\usepackage{longtable}
\usepackage{float}
\usepackage{placeins}
\usepackage{microtype}
\usepackage{graphicx}
\usepackage{xcolor}
\usepackage{xspace}
\usepackage{fancyhdr}
\usepackage[round]{natbib}
\usepackage{url}
\usepackage{xurl}
\usepackage{hyperref}
\hypersetup{colorlinks=true, linkcolor=blue, citecolor=blue, urlcolor=blue}
\hypersetup{pdftitle={How Long Is Long-Horizon? What the Label Tells Us About Task Length for LLM Agents},
  pdfauthor={Zihan Chen, Di Mu},
  pdfkeywords={long-horizon tasks, long-horizon agents, LLM agents, agent evaluation, agent benchmarks, task length, construct validity, meta-research}}

\xspaceaddexceptions{\%}
\newcommand{\AboveTen}{0.55\xspace}
\newcommand{\AboveTenHi}{0.68\xspace}
\newcommand{\AboveTenLo}{0.42\xspace}
\newcommand{\AboveTenNa}{208\xspace}
\newcommand{\AboveTenNb}{22\xspace}
\newcommand{\AboveTenPct}{55\xspace}
\newcommand{\AboveTenPctHi}{68\xspace}
\newcommand{\AboveTenPctLo}{42\xspace}
\newcommand{\AdjCutoffValue}{one\xspace}
\newcommand{\AdjCutoffs}{50\xspace}
\newcommand{\AdjCutoffsNot}{three\xspace}
\newcommand{\AdjNoLabelReq}{15\xspace}
\newcommand{\AdjTailChanged}{one\xspace}
\newcommand{\AdjTailPapers}{54\xspace}
\newcommand{\AgentFrameAbs}{1,021\xspace}
\newcommand{\AgentFrameAll}{18,648\xspace}
\newcommand{\AgentFrameNone}{17,094\xspace}
\newcommand{\AgentFrameTitle}{533\xspace}
\newcommand{\AgentLabelTwentySixHtwoK}{823\xspace}
\newcommand{\AgentShareTwentyFourHone}{1.6\xspace}
\newcommand{\AgentShareTwentySixHtwo}{10.3\xspace}
\newcommand{\AgentTitledTwentySixHtwo}{8,000\xspace}
\newcommand{\AnyRefObservedShare}{69\xspace}
\newcommand{\AucAN}{0.66\xspace}
\newcommand{\AucANHi}{0.76\xspace}
\newcommand{\AucANLo}{0.54\xspace}
\newcommand{\AucFarTN}{0.75\xspace}
\newcommand{\AucFarTNHi}{0.82\xspace}
\newcommand{\AucFarTNLo}{0.67\xspace}
\newcommand{\AucHeadWholeTN}{0.51\xspace}
\newcommand{\AucHeadWholeTNHi}{0.59\xspace}
\newcommand{\AucHeadWholeTNLo}{0.43\xspace}
\newcommand{\AucObsTN}{0.76\xspace}
\newcommand{\AucObsTNHi}{0.85\xspace}
\newcommand{\AucObsTNLo}{0.68\xspace}
\newcommand{\AucOneUnitTN}{0.73\xspace}
\newcommand{\AucOneUnitTNHi}{0.82\xspace}
\newcommand{\AucOneUnitTNLo}{0.64\xspace}
\newcommand{\AucReqTN}{0.80\xspace}
\newcommand{\AucReqTNHi}{0.93\xspace}
\newcommand{\AucReqTNLo}{0.64\xspace}
\newcommand{\AucReqTNNa}{64\xspace}
\newcommand{\AucReqTNNb}{15\xspace}
\newcommand{\AucStratTN}{0.81\xspace}
\newcommand{\AucStratTNHi}{0.89\xspace}
\newcommand{\AucStratTNLo}{0.72\xspace}
\newcommand{\AucStratTNPct}{81\xspace}
\newcommand{\AucTA}{0.59\xspace}
\newcommand{\AucTAHi}{0.68\xspace}
\newcommand{\AucTALo}{0.49\xspace}
\newcommand{\AucTN}{0.76\xspace}
\newcommand{\AucTNHi}{0.83\xspace}
\newcommand{\AucTNLo}{0.68\xspace}
\newcommand{\AucTNPct}{76\xspace}
\newcommand{\AucTrain}{0.63\xspace}
\newcommand{\AucTrainHi}{0.69\xspace}
\newcommand{\AucTrainLo}{0.58\xspace}
\newcommand{\BandGeThousand}{4\xspace}
\newcommand{\BandHundredThousand}{19\xspace}
\newcommand{\BandLtTen}{20\xspace}
\newcommand{\BandLtThirty}{50\xspace}
\newcommand{\BandTenThirty}{30\xspace}
\newcommand{\BandThirtyHundred}{28\xspace}
\newcommand{\BenchAlfworldMed}{14\xspace}
\newcommand{\BenchAlfworldObsN}{22\xspace}
\newcommand{\BenchBrowsecompMed}{71\xspace}
\newcommand{\BenchDistinct}{917\xspace}
\newcommand{\BenchOnceShare}{81\xspace}
\newcommand{\BenchRangeFactor}{8\xspace}
\newcommand{\BenchRangeN}{13\xspace}
\newcommand{\BenchSweverifiedMed}{76\xspace}
\newcommand{\BenchWebshopMed}{7\xspace}
\newcommand{\BenchWebshopObsN}{7\xspace}
\newcommand{\BinHundred}{0.55\xspace}
\newcommand{\BinTen}{0.72\xspace}
\newcommand{\BinTenHi}{0.79\xspace}
\newcommand{\BinTenLo}{0.65\xspace}
\newcommand{\BinThirty}{0.67\xspace}
\newcommand{\BothAlsoLong}{19\xspace}
\newcommand{\BothGaiaLong}{32\xspace}
\newcommand{\BothShortSuites}{59\xspace}
\newcommand{\BothSweLong}{31\xspace}
\newcommand{\BothVerified}{7\xspace}
\newcommand{\BothWebshopLong}{41\xspace}
\newcommand{\CalledLongShare}{87\xspace}
\newcommand{\CapStepsMed}{60\xspace}
\newcommand{\ClaimHoursN}{38\xspace}
\newcommand{\ClaimHoursReach}{11\xspace}
\newcommand{\ClaimHoursTested}{18\xspace}
\newcommand{\ClaimHundredsFarReach}{12\xspace}
\newcommand{\ClaimHundredsMed}{41\xspace}
\newcommand{\ClaimHundredsN}{32\xspace}
\newcommand{\ClaimHundredsReach}{4\xspace}
\newcommand{\ClaimHundredsWithAny}{26\xspace}
\newcommand{\ClaimHundredsWithCount}{24\xspace}
\newcommand{\CntMed}{30\xspace}
\newcommand{\CntMedHi}{35\xspace}
\newcommand{\CntMedLo}{23\xspace}
\newcommand{\CntMedYearTwentyFive}{15\xspace}
\newcommand{\CntMedYearTwentySix}{33\xspace}
\newcommand{\CntNYearTwentyFive}{43\xspace}
\newcommand{\CntNYearTwentySix}{326\xspace}
\newcommand{\CntOrders}{2.2\xspace}
\newcommand{\CntPfive}{4.5\xspace}
\newcommand{\CntPninetyfive}{701\xspace}
\newcommand{\CntQone}{12\xspace}
\newcommand{\CntQthree}{84\xspace}
\newcommand{\CntSpreadRatio}{157\xspace}
\newcommand{\CodedA}{120\xspace}
\newcommand{\CodedAll}{1,295\xspace}
\newcommand{\CodedN}{201\xspace}
\newcommand{\CodedR}{59\xspace}
\newcommand{\CodedT}{915\xspace}
\newcommand{\CrossLongMed}{30\xspace}
\newcommand{\CrossLongN}{484\xspace}
\newcommand{\CrossLongSuites}{332\xspace}
\newcommand{\CrossProb}{30\xspace}
\newcommand{\CrossShortMed}{13\xspace}
\newcommand{\CrossShortN}{14\xspace}
\newcommand{\CrossShortSuites}{12\xspace}
\newcommand{\CtxManaged}{40\xspace}
\newcommand{\CtxStated}{20\xspace}
\newcommand{\CutFarN}{30\xspace}
\newcommand{\CutFarRho}{0.78\xspace}
\newcommand{\CutFarRhoHi}{0.90\xspace}
\newcommand{\CutFarRhoLo}{0.57\xspace}
\newcommand{\CutOwnCutMax}{1{,}000\xspace}
\newcommand{\CutOwnCutMin}{6\xspace}
\newcommand{\CutOwnN}{28\xspace}
\newcommand{\CutOwnRatioMed}{1.00\xspace}
\newcommand{\CutOwnRatioQone}{0.54\xspace}
\newcommand{\CutOwnRatioQthree}{1.17\xspace}
\newcommand{\CutOwnRho}{0.62\xspace}
\newcommand{\CutOwnRhoHi}{0.83\xspace}
\newcommand{\CutOwnRhoLo}{0.29\xspace}
\newcommand{\CutOwnSpread}{167\xspace}
\newcommand{\CutOwnWithinTwo}{20\xspace}
\newcommand{\DefGloss}{49\xspace}
\newcommand{\DefNoNumber}{62\xspace}
\newcommand{\DefNone}{13\xspace}
\newcommand{\DefOwnSize}{21\xspace}
\newcommand{\DefPassing}{11\xspace}
\newcommand{\DefThreshold}{6\xspace}
\newcommand{\DepOnlyMed}{21\xspace}
\newcommand{\DepOnlyN}{152\xspace}
\newcommand{\DimContext}{16\xspace}
\newcommand{\DimPersistence}{13\xspace}
\newcommand{\DimSteps}{41\xspace}
\newcommand{\DimStructure}{32\xspace}
\newcommand{\DimTime}{11\xspace}
\newcommand{\DomSoftwareMed}{82\xspace}
\newcommand{\DomToolsMed}{16\xspace}
\newcommand{\DomTopHi}{20\xspace}
\newcommand{\DomTopLo}{15\xspace}
\newcommand{\EligAgent}{72\xspace}
\newcommand{\EligAgentHi}{75\xspace}
\newcommand{\EligAgentLo}{69\xspace}
\newcommand{\EligHistory}{15\xspace}
\newcommand{\EligNoEval}{1\xspace}
\newcommand{\EligNoEvalK}{13\xspace}
\newcommand{\EligNotAgent}{28\xspace}
\newcommand{\EligNotAgentK}{255\xspace}
\newcommand{\EligNotLm}{6\xspace}
\newcommand{\EligNotLmK}{53\xspace}
\newcommand{\EligSingle}{6\xspace}
\newcommand{\ExFarHundredDiff}{17\xspace}
\newcommand{\ExFarHundredDiffHi}{28\xspace}
\newcommand{\ExFarHundredDiffLo}{6\xspace}
\newcommand{\ExHundredDiff}{10\xspace}
\newcommand{\ExHundredDiffHi}{19\xspace}
\newcommand{\ExHundredDiffLo}{0\xspace}
\newcommand{\ExHundredN}{11\xspace}
\newcommand{\ExHundredT}{21\xspace}
\newcommand{\ExTenDiff}{44\xspace}
\newcommand{\ExTenDiffHi}{57\xspace}
\newcommand{\ExTenDiffLo}{30\xspace}
\newcommand{\ExTenN}{39\xspace}
\newcommand{\ExTenT}{83\xspace}
\newcommand{\ExThirtyN}{16\xspace}
\newcommand{\ExThirtyT}{51\xspace}
\newcommand{\ExThreeHundredN}{2\xspace}
\newcommand{\ExThreeHundredT}{9\xspace}
\newcommand{\FarBandGeHundred}{36\xspace}
\newcommand{\FarBandGeThousand}{8\xspace}
\newcommand{\FarMed}{51\xspace}
\newcommand{\FarQone}{20\xspace}
\newcommand{\FarQthree}{170\xspace}
\newcommand{\FillAucTN}{0.74\xspace}
\newcommand{\FillAucTNHi}{0.81\xspace}
\newcommand{\FillAucTNLo}{0.67\xspace}
\newcommand{\FillCoverage}{75\xspace}
\newcommand{\FillLooFold}{1.5\xspace}
\newcommand{\FillLooN}{172\xspace}
\newcommand{\FillLooWithinTwo}{67\xspace}
\newcommand{\FillMed}{27\xspace}
\newcommand{\FillOnlyMed}{22\xspace}
\newcommand{\FillOnlyN}{125\xspace}
\newcommand{\FillUnresolved}{166\xspace}
\newcommand{\FrameT}{915\xspace}
\newcommand{\GapDrop}{34\xspace}
\newcommand{\GapDropHi}{46\xspace}
\newcommand{\GapDropLo}{21\xspace}
\newcommand{\GradACntMed}{19\xspace}
\newcommand{\GradACntN}{43\xspace}
\newcommand{\GradACntQone}{6.6\xspace}
\newcommand{\GradACntQthree}{54\xspace}
\newcommand{\GradACoded}{120\xspace}
\newcommand{\GradAMultiN}{87\xspace}
\newcommand{\GradNCntMed}{6.3\xspace}
\newcommand{\GradNCntN}{56\xspace}
\newcommand{\GradNCntQone}{4.0\xspace}
\newcommand{\GradNCntQthree}{23\xspace}
\newcommand{\GradNCoded}{201\xspace}
\newcommand{\GradNMultiN}{118\xspace}
\newcommand{\GradTCntMed}{30\xspace}
\newcommand{\GradTCntN}{251\xspace}
\newcommand{\GradTCntQone}{13\xspace}
\newcommand{\GradTCntQthree}{79\xspace}
\newcommand{\GradTCoded}{533\xspace}
\newcommand{\GradTMultiN}{450\xspace}
\newcommand{\HeadRefMed}{56\xspace}
\newcommand{\HeadRefN}{489\xspace}
\newcommand{\HeadRefQone}{39\xspace}
\newcommand{\HeadRefQthree}{75\xspace}
\newcommand{\HeadWholeNMed}{60\xspace}
\newcommand{\HeadWholeTMed}{58\xspace}
\newcommand{\HistSessionsMed}{21\xspace}
\newcommand{\HistSessionsN}{38\xspace}
\newcommand{\HistTokensMed}{77\xspace}
\newcommand{\HistTokensN}{63\xspace}
\newcommand{\NAnyCount}{405\xspace}
\newcommand{\NBodyStepsWith}{5.9\xspace}
\newcommand{\NBodyStepsWithout}{6.3\xspace}
\newcommand{\NBodyWithShare}{39\xspace}
\newcommand{\NCount}{369\xspace}
\newcommand{\NCountObs}{298\xspace}
\newcommand{\NCountReq}{115\xspace}
\newcommand{\NEvalLm}{849\xspace}
\newcommand{\NExampleOnly}{36\xspace}
\newcommand{\NMulti}{660\xspace}
\newcommand{\NewBenchPapers}{45\xspace}
\newcommand{\ObsMed}{38\xspace}
\newcommand{\ObsQone}{15\xspace}
\newcommand{\ObsQthree}{103\xspace}
\newcommand{\PosCutMed}{12\xspace}
\newcommand{\PosCutN}{35\xspace}
\newcommand{\PosCutQone}{10\xspace}
\newcommand{\PosCutQthree}{30\xspace}
\newcommand{\PosCutSixThirty}{27\xspace}
\newcommand{\PosNBelowTen}{61\xspace}
\newcommand{\PosNMed}{6.3\xspace}
\newcommand{\PosTBelowTen}{17\xspace}
\newcommand{\ReaderNElig}{118\xspace}
\newcommand{\ReaderNGeHundredShare}{5\xspace}
\newcommand{\ReaderNGeTenShare}{19\xspace}
\newcommand{\ReaderNNoCountShare}{53\xspace}
\newcommand{\ReaderTElig}{450\xspace}
\newcommand{\ReaderTGeHundredShare}{12\xspace}
\newcommand{\ReaderTGeTenShare}{46\xspace}
\newcommand{\ReaderTNoCountShare}{44\xspace}
\newcommand{\RefStepsN}{228\xspace}
\newcommand{\RefStepsRho}{$-$0.07\xspace}
\newcommand{\RefWholeGeHundred}{48\xspace}
\newcommand{\RefWholeHi}{0.02\xspace}
\newcommand{\RefWholeLo}{$-$0.26\xspace}
\newcommand{\RefWholeLtTen}{64\xspace}
\newcommand{\RefWholeN}{200\xspace}
\newcommand{\RefWholeRho}{$-$0.12\xspace}
\newcommand{\RefWholeTenThirty}{57\xspace}
\newcommand{\RefWholeThirtyHundred}{52\xspace}
\newcommand{\RegSrcHuman}{12\xspace}
\newcommand{\RegSrcRequired}{8\xspace}
\newcommand{\RegSrcTotal}{48\xspace}
\newcommand{\RelContextAgree}{85\xspace}
\newcommand{\RelContextKappa}{0.77\xspace}
\newcommand{\RelCutoffN}{59\xspace}
\newcommand{\RelCutoffPosA}{2\xspace}
\newcommand{\RelDefAgree}{97\xspace}
\newcommand{\RelDefKappa}{0.95\xspace}
\newcommand{\RelEligAgree}{99\xspace}
\newcommand{\RelEligKappa}{0.96\xspace}
\newcommand{\RelFarIdentical}{76\xspace}
\newcommand{\RelFarN}{34\xspace}
\newcommand{\RelFarWithinTwo}{97\xspace}
\newcommand{\RelHumanN}{55\xspace}
\newcommand{\RelHumanPosA}{3\xspace}
\newcommand{\RelN}{72\xspace}
\newcommand{\RelReqPosA}{5\xspace}
\newcommand{\RelReqPosAgree}{75\xspace}
\newcommand{\RelReqPosB}{3\xspace}
\newcommand{\RelReqPosBoth}{3\xspace}
\newcommand{\RelSblAgree}{98\xspace}
\newcommand{\RelSblKappa}{0.90\xspace}
\newcommand{\RelStatesStepsAgree}{95\xspace}
\newcommand{\RelStatesStepsKappa}{0.89\xspace}
\newcommand{\RelStepsIdentical}{80\xspace}
\newcommand{\RelStepsN}{30\xspace}
\newcommand{\RelStepsWithinTwo}{100\xspace}
\newcommand{\RepAgentTime}{21\xspace}
\newcommand{\RepAnyLength}{80\xspace}
\newcommand{\RepCapOnly}{12\xspace}
\newcommand{\RepCount}{56\xspace}
\newcommand{\RepCountBoth}{7\xspace}
\newcommand{\RepCountObs}{45\xspace}
\newcommand{\RepCountReq}{17\xspace}
\newcommand{\RepCountTwentyFiveHtwo}{62\xspace}
\newcommand{\RepCountTwentySixHone}{61\xspace}
\newcommand{\RepCountTwentySixHtwo}{52\xspace}
\newcommand{\RepHuman}{5\xspace}
\newcommand{\RepNoCount}{44\xspace}
\newcommand{\RepNothing}{8\xspace}
\newcommand{\RepRequired}{40\xspace}
\newcommand{\RepStepCap}{44\xspace}
\newcommand{\RepTaken}{65\xspace}
\newcommand{\RepTokens}{28\xspace}
\newcommand{\ReqBandLtTen}{32\xspace}
\newcommand{\ReqMed}{16\xspace}
\newcommand{\ReqMedYearTwentyFive}{13\xspace}
\newcommand{\ReqMedYearTwentySix}{17\xspace}
\newcommand{\ReqQone}{7.5\xspace}
\newcommand{\ReqQthree}{45\xspace}
\newcommand{\RobotAgentTasks}{28\xspace}
\newcommand{\RobotCoded}{59\xspace}
\newcommand{\RobotNotLmShare}{49\xspace}
\newcommand{\RobotSubtasksMax}{7\xspace}
\newcommand{\RobotSubtasksMed}{5\xspace}
\newcommand{\RobotSubtasksMin}{2\xspace}
\newcommand{\RobotSubtasksN}{13\xspace}
\newcommand{\SblAny}{23\xspace}
\newcommand{\SblAxisLength}{41\xspace}
\newcommand{\SblAxisObserved}{3\xspace}
\newcommand{\SblBaseN}{71\xspace}
\newcommand{\SblCand}{149\xspace}
\newcommand{\SblCandAbs}{10\xspace}
\newcommand{\SblCandTitle}{139\xspace}
\newcommand{\SblDropHi}{35\xspace}
\newcommand{\SblDropLo}{19\xspace}
\newcommand{\SblDropMed}{25\xspace}
\newcommand{\SblFailed}{4\xspace}
\newcommand{\SblFallN}{67\xspace}
\newcommand{\SblFlagged}{79\xspace}
\newcommand{\SblFound}{75\xspace}
\newcommand{\SblGainDiff}{3.1\xspace}
\newcommand{\SblGainDiffHi}{8.3\xspace}
\newcommand{\SblGainDiffLo}{0.1\xspace}
\newcommand{\SblGainEqualN}{3\xspace}
\newcommand{\SblGainLargerN}{28\xspace}
\newcommand{\SblGainN}{44\xspace}
\newcommand{\SblGainSmallerN}{13\xspace}
\newcommand{\SblLongFromMax}{323\xspace}
\newcommand{\SblLongFromMed}{18\xspace}
\newcommand{\SblLongFromMin}{3\xspace}
\newcommand{\SblLongFromN}{25\xspace}
\newcommand{\SblPBaseN}{32\xspace}
\newcommand{\SblPDropHi}{48\xspace}
\newcommand{\SblPDropLo}{16\xspace}
\newcommand{\SblPDropMed}{23\xspace}
\newcommand{\SblPFallN}{29\xspace}
\newcommand{\SblPGainDiff}{3.2\xspace}
\newcommand{\SblPGainDiffHi}{9.7\xspace}
\newcommand{\SblPGainDiffLo}{0.0\xspace}
\newcommand{\SblPGainEqualN}{2\xspace}
\newcommand{\SblPGainLargerLogitN}{13\xspace}
\newcommand{\SblPGainLargerN}{12\xspace}
\newcommand{\SblPGainN}{18\xspace}
\newcommand{\SblPGainSmallerLogitN}{4\xspace}
\newcommand{\SblPGainSmallerN}{4\xspace}
\newcommand{\SblPN}{33\xspace}
\newcommand{\SblPTBaseN}{30\xspace}
\newcommand{\SblPTFallN}{28\xspace}
\newcommand{\SblPartialN}{14\xspace}
\newcommand{\SblPrimaryOutcome}{61\xspace}
\newcommand{\SblSeveral}{21\xspace}
\newcommand{\ScaleClaimAny}{41\xspace}
\newcommand{\SnapshotRecords}{3,306,384\xspace}
\newcommand{\SplitAAgent}{72\xspace}
\newcommand{\SplitAMed}{36\xspace}
\newcommand{\SplitAStates}{52\xspace}
\newcommand{\SplitBAgent}{70\xspace}
\newcommand{\SplitBMed}{31\xspace}
\newcommand{\SplitBStates}{58\xspace}
\newcommand{\SrcAgree}{96\xspace}
\newcommand{\SrcEarlier}{3\xspace}
\newcommand{\SrcKappa}{0.87\xspace}
\newcommand{\SrcN}{47\xspace}
\newcommand{\SrcOwn}{3\xspace}
\newcommand{\SrcReasonAgree}{96\xspace}
\newcommand{\SrcReasonKappa}{0.87\xspace}
\newcommand{\SrcStip}{39\xspace}
\newcommand{\SrcStipNoReason}{29\xspace}
\newcommand{\SrcStipReason}{10\xspace}
\newcommand{\SrcSystem}{2\xspace}
\newcommand{\StepsNewBenchMed}{35\xspace}
\newcommand{\StepsNoTrainMed}{37\xspace}
\newcommand{\StepsOldBenchMed}{23\xspace}
\newcommand{\StepsTrainMed}{19\xspace}
\newcommand{\StmtClaim}{88\xspace}
\newcommand{\StmtStandard}{11\xspace}
\newcommand{\StrictCenAuc}{0.77\xspace}
\newcommand{\StrictCenAucHi}{0.88\xspace}
\newcommand{\StrictCenAucLo}{0.65\xspace}
\newcommand{\StrictCenAucNa}{123\xspace}
\newcommand{\StrictCenAucNb}{31\xspace}
\newcommand{\StrictCenMed}{30\xspace}
\newcommand{\StrictCenN}{179\xspace}
\newcommand{\StrictMidMed}{28\xspace}
\newcommand{\StrictMidN}{204\xspace}
\newcommand{\SubCalledAuc}{0.77\xspace}
\newcommand{\SubCalledAucHi}{0.85\xspace}
\newcommand{\SubCalledAucLo}{0.69\xspace}
\newcommand{\SubCalledNa}{219\xspace}
\newcommand{\SubDepAuc}{0.72\xspace}
\newcommand{\SubDepAucHi}{0.81\xspace}
\newcommand{\SubDepAucLo}{0.61\xspace}
\newcommand{\SubDepNa}{51\xspace}
\newcommand{\SubDepNb}{56\xspace}
\newcommand{\SubNewAuc}{0.74\xspace}
\newcommand{\SubNewAucHi}{0.84\xspace}
\newcommand{\SubNewAucLo}{0.64\xspace}
\newcommand{\SubNewNa}{121\xspace}
\newcommand{\SubNewNb}{37\xspace}
\newcommand{\SubOldAuc}{0.83\xspace}
\newcommand{\SubOldAucHi}{0.92\xspace}
\newcommand{\SubOldAucLo}{0.72\xspace}
\newcommand{\TextAll}{2,415\xspace}
\newcommand{\TextArxiv}{79\xspace}
\newcommand{\TextBulk}{2,336\xspace}
\newcommand{\TextOlder}{28\xspace}
\newcommand{\ThrAll}{47\xspace}
\newcommand{\ThrBinMax}{291\xspace}
\newcommand{\ThrBinMin}{6\xspace}
\newcommand{\ThrBinN}{22\xspace}
\newcommand{\ThrDefMax}{200\xspace}
\newcommand{\ThrDefMin}{10\xspace}
\newcommand{\ThrDefN}{7\xspace}
\newcommand{\ThrInclMax}{1,000\xspace}
\newcommand{\ThrInclMin}{6\xspace}
\newcommand{\ThrInclN}{6\xspace}
\newcommand{\ThrKindBin}{23\xspace}
\newcommand{\ThrKindDef}{15\xspace}
\newcommand{\ThrKindIncl}{9\xspace}
\newcommand{\ThrLeTen}{16\xspace}
\newcommand{\ThrMax}{1,000\xspace}
\newcommand{\ThrMed}{12\xspace}
\newcommand{\ThrMin}{6\xspace}
\newcommand{\ThrN}{35\xspace}
\newcommand{\ThrOther}{4\xspace}
\newcommand{\ThrSmallLeTen}{14\xspace}
\newcommand{\ThrSmallMax}{1,001\xspace}
\newcommand{\ThrSmallMin}{6\xspace}
\newcommand{\ThrStrictOps}{9\xspace}
\newcommand{\ThrSubtasks}{3\xspace}
\newcommand{\ThrTime}{4\xspace}
\newcommand{\ThrTokens}{1\xspace}
\newcommand{\TimeGeHour}{38\xspace}
\newcommand{\TimeMed}{30\xspace}
\newcommand{\TimeN}{136\xspace}
\newcommand{\TimePninetyHours}{27\xspace}
\newcommand{\TimePten}{1.0\xspace}
\newcommand{\TitleAll}{1,472\xspace}
\newcommand{\TitleComparative}{two\xspace}
\newcommand{\TitleLang}{893\xspace}
\newcommand{\TitleLangTwentyFourHone}{2\xspace}
\newcommand{\TitleLangTwentySixHtwo}{533\xspace}
\newcommand{\TitleOther}{187\xspace}
\newcommand{\TitleRecovered}{22\xspace}
\newcommand{\TitleRobot}{392\xspace}
\newcommand{\TokMedK}{371\xspace}
\newcommand{\TokN}{187\xspace}
\newcommand{\TokPninetyM}{52\xspace}
\newcommand{\TokPtenK}{15\xspace}
\newcommand{\TrainsModel}{41\xspace}
\newcommand{\TrendAdjFactor}{2.0\xspace}
\newcommand{\TrendAdjHi}{2.8\xspace}
\newcommand{\TrendAdjLo}{1.4\xspace}
\newcommand{\TrendFactor}{2.2\xspace}
\newcommand{\TrendHi}{3.1\xspace}
\newcommand{\TrendLo}{1.6\xspace}
\newcommand{\TrendObsFactor}{2.0\xspace}
\newcommand{\TrendObsHi}{3.1\xspace}
\newcommand{\TrendObsLo}{1.3\xspace}
\newcommand{\TrendObsN}{298\xspace}
\newcommand{\TrendRatio}{1.4\xspace}
\newcommand{\TrendRatioHi}{2.7\xspace}
\newcommand{\TrendRatioLo}{0.7\xspace}
\newcommand{\TrendReqFactor}{1.4\xspace}
\newcommand{\TrendReqHi}{2.5\xspace}
\newcommand{\TrendReqLo}{0.8\xspace}
\newcommand{\TrendReqN}{115\xspace}
\newcommand{\UnitModelMed}{47\xspace}
\newcommand{\UnitModelN}{36\xspace}
\newcommand{\UnitStepsMed}{25\xspace}
\newcommand{\UnitStepsN}{146\xspace}
\newcommand{\UnitToolMed}{41\xspace}
\newcommand{\UnitToolN}{71\xspace}
\newcommand{\UnitTurnsMed}{22\xspace}
\newcommand{\UnitTurnsN}{116\xspace}
\newcommand{\WhereNOnlyText}{24\xspace}
\newcommand{\WhereNTableApp}{73\xspace}
\newcommand{\WhereTOnlyText}{21\xspace}
\newcommand{\WhereTTableApp}{67\xspace}
\newcommand{\WindowAny}{6,408\xspace}
\newcommand{\WithinLarger}{12\xspace}
\newcommand{\WithinLongMin}{7\xspace}
\newcommand{\WithinN}{12\xspace}
\newcommand{\WithinRatioMed}{3.6\xspace}
\newcommand{\WithinShortMax}{37\xspace}

\title{How Long Is Long-Horizon?\\What the Label Tells Us About\\Task Length for LLM Agents}

\author{
  Zihan Chen \\
  Stevens Institute of Technology \\
  Hoboken, NJ, USA \\
  \texttt{zchen61@stevens.edu} \\
  \And
  Di Mu \\
  Northeastern University \\
  Seattle, WA, USA \\
  \texttt{mu.d@northeastern.edu} \\
}

\begin{document}
\maketitle

\begin{abstract}
``Long-horizon'' is a common label in research on LLM agents, AI agents built on large language models.
In the second half of 2026, \AgentShareTwentySixHtwo\% of arXiv papers on such systems with ``agent'' in the title use it in the title or abstract.
Papers on long-horizon agents do not agree on what it means.
As a question of validity, which inferences about task length does the label support?
This audit of agent evaluation codes the full texts of \CodedAll papers: all \CodedT screened computer-science papers of 2025 and 2026 with the label in the title, and three comparison groups, among them papers on AI agents without it in title or abstract.
Each recorded length is tied to a verbatim passage that a program checks.
Steps a task requires and steps a system took are counted apart.
Of the title papers, \NMulti evaluate multi-step task execution, and \NCount allow a typical count of steps, with a median of \CntMed and a middle 90\% from \CntPfive to \CntPninetyfive.
The label supports a ranking.
Among agent papers with a count, a paper with the label in its title has the larger count than one without it in \AucTNPct\% of pairings, and in \AucStratTNPct\% within the same setting and half-year.
Above the low end of the scale, it does not support a level.
\ExTenT\% of labelled papers reach ten steps, against \ExTenN\% of unlabelled ones; only \ExHundredT\% and \ExHundredN\% reach 100.
Standards for ``long'' are local.
\DefThreshold\% of the papers give a numeric cutoff; in steps these run from \ThrMin to \ThrMax and follow each paper's own tasks.
Some agent benchmarks hold long-horizon tasks in one paper and are the short contrast in another.
Where papers print whole-task success by task length, the strongest baseline does worse on the longest tasks than on the shortest in \SblPFallN of \SblPBaseN papers.
A title with the label ranks a paper's tasks; it does not measure them.
We propose a horizon statement that says what is called long and relative to what, and reports required length, observed effort and limits separately.
\end{abstract}

\keywords{long-horizon tasks \and long-horizon agents \and LLM agents \and agent evaluation \and agent benchmarks \and task length \and construct validity \and meta-research}

\section{Introduction}
\label{sec:intro}

\begin{figure}[t]
  \centering
  \includegraphics[width=\linewidth]{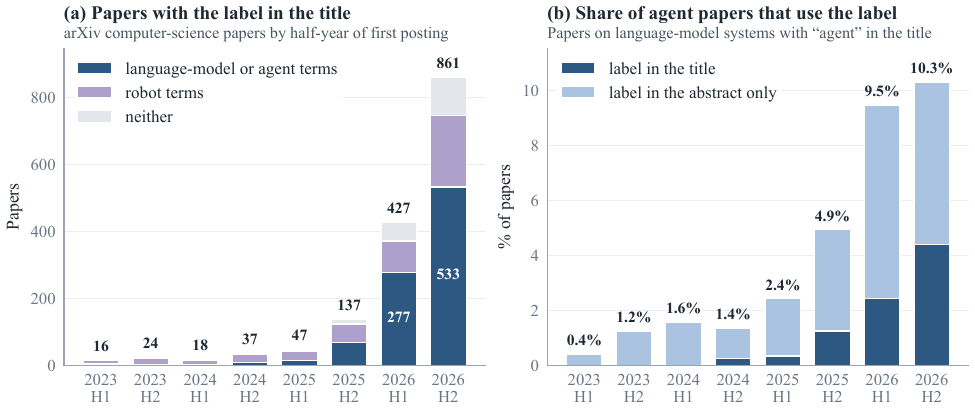}
  \caption{Growth of the label on arXiv. (a) Computer-science papers with ``long-horizon'' in the title, by half-year of first posting and by the keyword screen of Section~\ref{sec:corpus}. (b) Among papers on language-model systems with ``agent'' in the title, the share that use the label in the title or only in the abstract; in the last half-year this is \AgentLabelTwentySixHtwoK of \AgentTitledTwentySixHtwo papers. Numbers above the bars are totals; numbers inside the bars of panel (a) count the papers with language-model or agent terms. The last half-year ends on 17 December 2026.}
  \label{fig:growth}
\end{figure}

How long is a long task?
The question matters because ``long-horizon'' has become the label under which research on AI agents states its ambition.
In the first half of 2024, \TitleLangTwentyFourHone arXiv papers on language-model systems carried the label in their title.
In the second half of 2026 there were \TitleLangTwentySixHtwo.
Over the same period the share of papers on language-model systems with ``agent'' in the title that use the label in the title or abstract rose from \AgentShareTwentyFourHone\% to \AgentShareTwentySixHtwo\% (Figure~\ref{fig:growth}).
The label says that a system was tested on tasks that take long.
It gives no number.

The best-known measurement of task length does give a number.
\citet{kwa2025measuring} define the time horizon of a model as the length of tasks, in the time a skilled person needs, that the model completes with a given reliability.
By that yardstick the best public models moved from around one hour in March 2025 to as much as 27 hours in late 2026 \citep{metr2026q4}.
The label is not tied to that yardstick or to any other.
One paper in our corpus counts a benchmark as long-horizon if it supports ``continuous execution of every task for at least 12 hours'' \citep{hu2026infrathon}.
Another, on the household benchmark ALFWorld, sorts tasks into ``Short (at most 4 actions), Medium (5--7), and Long (more than 7)'' \citep{ye2026travel}.
Both papers have the label in the title.

Earlier work notes that definitions of the horizon are inconsistent across benchmarks \citep{wang2026mirage}.
That leaves open what a reader can still take from the label, and three answers are possible.
The label may say nothing about length once the research setting is known, because its definitions are inconsistent.
It may name a level, a category of tasks above some boundary; papers use it this way when they attach a cutoff to it or sort benchmarks by it.
Or it may give an order, placing a paper's tasks above those of comparable papers without fixing how long they are.
Measurement theory treats the choice as a question of validity: what is validated is an inference drawn from an indicator, and ``more-ambitious claims require more support than less-ambitious claims'' \citep{kane2013validating}.
An order is the modest claim, and a level is the ambitious one.

This paper asks which inferences about task length the label supports.
We take every arXiv computer-science paper first posted between January 2025 and mid-December 2026 with ``long-horizon'' in the title, \TitleAll in all, and keep the \FrameT that a keyword screen and a reading of the remaining titles assign to language-model systems.
We add three comparison groups: robot papers with the label in the title, agent papers that use the label only in the abstract, and agent papers that do not use it in title or abstract.
The full text of \CodedAll papers is coded under a written codebook.
The codebook records what kind of evaluation the paper reports, how it explains the term, which benchmarks it uses, and every statement of how long the evaluated tasks are, in steps, tokens, run time or human time.
Every recorded length, definition and result carries a verbatim passage, and a program checks each passage and each number against the paper's text.
Counts of steps are kept apart by what they count: the steps a task requires, and the steps a system took.

\paragraph{Findings.}
The label covers several things.
\EligAgent\% of the title papers evaluate multi-step task execution by a language-model system; in \EligHistory\% what is long is a history that the system is asked about.
Of the \NMulti papers with multi-step tasks, \NCount state enough to give a typical count of steps, a central figure for how many steps their tasks take.
The median is \CntMed steps, the middle half of the papers runs from \CntQone to \CntQthree, and the middle 90\% from \CntPfive to \CntPninetyfive, a factor of \CntSpreadRatio.
Most of these counts are steps that a system took.
Where papers state the steps a task requires, the median is \ReqMed.

The label supports a ranking.
Among papers with ``agent'' in the title, a paper with the label in its title reports a larger count than a paper without the label in \AucTNPct\% of pairings, where 50\% would mean no difference.
Within the same setting, such as web use or software engineering, and the same half-year, the share is \AucStratTNPct\%.
The result holds for required counts and for observed counts separately.
It holds among papers that build their own benchmark, and among papers that explain the term by dependencies between steps and not by their number.

Above the low end of the scale, the label does not support a level.
\ExTenT\% of the labelled papers reach ten steps, against \ExTenN\% of the unlabelled ones.
At 100 steps the shares are \ExHundredT\% and \ExHundredN\%: a labelled paper is about twice as likely to reach that length, and most labelled papers do not.
Among papers that reach ten steps, a labelled paper has the larger count in \AboveTenPct\% of pairings, with an interval from \AboveTenPctLo\% to \AboveTenPctHi\%.

Standards for ``long'' are local.
\DefThreshold\% of the papers give a number that separates long from not long.
Where such cutoffs are stated in steps they run from \ThrMin to \ThrMax, with a median of \ThrMed.
They follow the paper's own tasks: the cutoff and the paper's own typical count have a rank correlation of \CutOwnRho, and the middle half of the cutoffs lies between \CutOwnRatioQone and \CutOwnRatioQthree times that count.
Of the \SrcN cutoffs, \SrcEarlier are taken from earlier work and \SrcStip are set by the authors as a rule or a partition.
One benchmark can carry both labels.
\BothAlsoLong of the \BothShortSuites benchmarks that some paper uses as its short contrast are called long-horizon by another paper.
SWE-bench Verified is ``the representative of bounded and short-horizon coding tasks'' in one paper \citep{li2026subagents} and one of ``two long-horizon benchmarks'' in another \citep{sun2025folding}.
Within a paper the order is kept: the set called long is longer than the set called short in all \WithinN papers that give counts for both.

Results by task length show what length does within a benchmark.
\SblAny\% of the papers report them.
Where whole-task success is printed by task length, the strongest baseline does worse on the longest group of tasks than on the shortest in \SblPFallN of \SblPBaseN papers.

A title with the label ranks a paper's tasks; it does not measure them.

\paragraph{Contributions.}
The paper makes three contributions.
To audits of how evaluation terms are used in language-technology research \citep{howcroft2020twenty,venkit2024audit,nigatu2024zeno} it adds a comparison sample, papers of the same kind and period that do not use the term.
The sample separates three properties of a term: whether authors agree on its definition, whether it orders the work it is attached to, and whether it supports an absolute claim.
For ``long-horizon'' the first is weak, the second is substantial, and the third depends on the level asked for.
To work on the validity of evaluation in language technology, which has examined metrics and benchmarks \citep{xiao2023evaluating,bean2025measuring}, it adds the vocabulary of titles as an object, with one label that is valid for one inference and not for another.
For practice it proposes a horizon statement, a short set of reporting fields that says what is called long and relative to what and then gives measure phrases, and it reports how often current papers already state each field.

\section{Background and Research Questions}
\label{sec:background}

\subsection{Yardsticks for the horizon of a task}

Several yardsticks for task length exist, and they measure different things.
The first is the number of decisions.
\citet{wang2026mirage} define the intrinsic horizon of a task as the minimum number of effective actions an optimal policy needs to complete it, a property of the task and not of the system that attempts it.
They note that an agent that takes 50 actions on a simple task because it keeps failing has not solved a long task.
\citet{jiang2026depth} show how far the two can diverge: in an audit of 734 terminal tasks the number of turns a model takes reflects the habits of the model as much as the demands of the task, and 94\% of the solved synthetic tasks pass within three turns.
The second yardstick is human time.
\citet{kwa2025measuring} measure a task by how long a skilled person needs for it and a model by the task length at which it succeeds half the time; their suites build on tasks with timed human attempts \citep{wijk2024rebench,rein2025hcast}.
The third is the resource the system consumes: tokens, model calls, or wall-clock time.
These yardsticks do not convert into one another.
\citet{metr2026timehorizons} state that the time horizon is a measure of the difficulty of a task and not of the time an agent spends on it, and that agents often finish in less time than a person because they take fewer actions.

Length matters for results.
When each step fails with a fixed probability, success falls geometrically with the number of steps \citep{ord2025halflife}, and small gains in per-step accuracy produce large gains in the length of task a model can finish \citep{sinha2025illusion}.
\citet{kim2026horizon} vary only the horizon of otherwise identical tasks and find that length alone destabilises the training of agent models.
\citet{peng2026residual} argue that a benchmark shows a long-horizon failure only if success on the full task falls short of what success on its stages predicts.
A result on a ``long-horizon'' benchmark therefore cannot be read without knowing the length that was tested.

A further view defines the horizon by dependence between steps and not by their number.
\citet{xu2026longds} build tasks in which later turns depend on analytical states set up earlier, ``with an average dependency span of 11.3 turns'', and suggest that ``the key bottleneck is maintaining a correct analytical state rather than increasing interaction budget''.
\citet{zhang2026deepplanning} note that ``most benchmarks still emphasize local, step-level reasoning rather than the global constrained optimization'' that planning requires.
On this view a short sequence with binding dependencies can be a long-horizon task, and a long sequence of independent steps need not be one.

Existing work shows that the term has several meanings.
\citet{wang2026mirage} write that ``horizon definitions are inconsistent'' across benchmarks and that evaluations use incompatible notions of task length.
\citet{jiang2026depth} measure the problem for one setting, terminal tasks, and \citet{liventsev2026longhorizon} review 150 evaluation suites for agent guardrails and name ``horizon compression'' as one of three recurring failures.
These studies define quantities on the side of the task, and none of the definitions sets a boundary that holds across settings.
None compares how authors use the term in titles and abstracts with what their evaluations document, and none has a comparison sample of papers that do not use the term.
The question that remains is how much of a stated quantity a reader can infer from the term.

\subsection{Audits of evaluation terms}

Language-technology research has audited its own vocabulary before.
\citet{howcroft2020twenty} annotate 165 papers on language generation and count more than 200 different terms for the qualities that human evaluations assess; they conclude that the field needs standard terminology and evaluation sheets.
\citet{venkit2024audit} examine 103 papers and find ``a lack of agreement with the term `hallucination'\,''; they complement the audit with a survey of 171 practitioners.
\citet{subramonian2023tango} find that tasks ``are generally not clearly and consistently conceptualized'', and \citet{lipton2019troubling} list the overloading of technical terms among the troubling habits of machine-learning writing.
An analysis of 3,334 papers on language generation finds automatic metrics applied ``without specifying which dimension of text generation they are intended to evaluate'' \citep{yang2026measuring}.

Two audits concern labels of degree, as ``long-horizon'' is.
\citet{nigatu2024zeno} analyse 150 papers that use ``low-resource'' and show that ``several interacting axes contribute to `low-resourcedness' of a language''.
\citet{goldman2024really} observe that many use cases are grouped under ``long-context'', a term ``defined simply by the total length of the model's input'', and argue that ``conflating different tasks by their context length is unproductive''.
They separate how much of the input is needed from how hard it is to find.
Both show that a label of degree can stand for several scales at once.

These audits show that authors use one term for different things.
They do not measure what the term still tells a reader, which takes papers that do not use the term and a quantity against which the term can be checked.

\subsection{What a label licenses}

Whether a label can be relied on depends on what it is relied on for.
Measurement theory makes this the definition of validity: ``it is the proposed score interpretations and uses that are validated and not the test or the test scores'' \citep{kane2013validating}.
The approach has reached the evaluation of language technology through work on metrics and benchmarks \citep{jacobs2021measurement,xiao2023evaluating,bean2025measuring}.
Applied to a label, the indicator is the phrase in a title and the criterion is the length that the paper documents for its evaluated tasks.
Each inference that a reader might draw from the title is then a separate claim with its own evidence (Table~\ref{tab:readings}).

Three readings of the label differ in how much they claim.
On the first, the label carries no information about length beyond the research setting: authors define the term inconsistently \citep{wang2026mirage}, and a term that is used inconsistently may sort papers by topic and nothing else.
On the second, it gives an order: the tasks of a labelled paper are longer than those of comparable papers, and no more is said.
On the third, it names a level, a category of tasks above a boundary that holds from paper to paper.
Papers use the label in this third way when they attach a cutoff to it, admit tasks to a benchmark by a minimum number of steps, or sort benchmarks by whether they support twelve hours of execution \citep{hu2026infrathon}.
Definitions that make the horizon a property of the task \citep{wang2026mirage} point the same way.
The readings part on observables.
An order predicts that labelled papers have the larger counts within one setting and period.
An order without a level predicts in addition that stated cutoffs follow each paper's own tasks and that one benchmark can be long in one paper and short in another.
A level predicts cutoffs that agree, a benchmark that keeps its label, and labelled papers that lie above the scale the label is used to name.

\begin{table}[t]
  \centering
  \small
  \begin{tabularx}{\linewidth}{@{}XXl@{}}
    \toprule
    Inference from the label & What has to hold & Evidence \\
    \midrule
    The tasks are longer than those of a comparable paper without the label & labelled papers have the larger counts within one setting and period & Section~\ref{sec:longer} \\
    The tasks reach a given length & most labelled papers reach it & Section~\ref{sec:longer} \\
    The tasks are long by a standard that other papers share & stated cutoffs agree, and a benchmark keeps its label from paper to paper & Sections~\ref{sec:definitions}, \ref{sec:local} \\
    A task requires the stated number of steps & the count belongs to the task, under a stated unit of action & Section~\ref{sec:reporting} \\
    The results show what length does to a system & results are broken down by the length of the task & Section~\ref{sec:tests} \\
    \bottomrule
  \end{tabularx}
  \caption{Inferences that a reader might draw from ``long-horizon'' in a title, what each needs, and where it is tested. The first is the claim of an order; the second and third are claims of a level.}
  \label{tab:readings}
\end{table}

The semantics of the word gives a reason to expect an order.
Gradable adjectives map objects onto a scale, and the positive form (``the task is long'') is true when the object exceeds a standard on that scale \citep{kennedy2005scale}.
For relative adjectives such as ``long'', ``tall'' and ``expensive'', the standard is not fixed by the word: it depends on the context \citep{kennedy2007vagueness}, for example through a comparison class \citep{klein1980semantics}.
A long walk and a long flight are both long, each for its class.
The class is usually left implicit \citep{lassiter2017adjectival}, and listeners infer it \citep{tessler2022warm}.
A measure phrase removes the dependence: ``a 200-step task'' means the same in every context, once it is said what one step is and whether the count belongs to the task or to a run.
A label built on a relative adjective therefore carries a comparison, and it carries a level only where its users share a standard.
Whether they do is an empirical matter.

Three things have to be kept apart for such a label: which property is meant, how it is counted, and where a boundary is drawn.
Measurement work calls the first two the construct and its operationalization \citep{cronbach1955construct,jacobs2021measurement}.
Work on machine-learning benchmarks finds that the concepts they claim to measure are often poorly defined or not defined at all \citep{raji2021everything,bean2025measuring}, and psychology has documented the same habit for scales \citep{flake2020measurement}.
For agents, \citet{kapoor2024agents} and \citet{zhu2025rigorous} show that evaluation practice often does not support the claims drawn from it.
Label-driven audits of the published record have been run for other claims in machine learning, for example the evaluation evidence behind recursive self-improvement \citep{chen2026auditing}.
Our study applies this approach to a label whose content is, on its face, a quantity.

\subsection{Research questions}

\begin{description}
  \item[RQ1] What do papers with ``long-horizon'' in the title evaluate, which lengths do they report, and how long are the tasks?
  \item[RQ2] How do these papers say what ``long'' means, and where do their standards come from?
  \item[RQ3] Which inferences about task length does the label support: are labelled tasks longer than the tasks of agent papers without the label, which lengths do they reach, and do the papers share a standard?
  \item[RQ4] How often do the papers supply results that connect task length to performance, and how have the reported lengths changed over the two years?
\end{description}

\section{Data and Method}
\label{sec:method}

The questions call for three things: every paper that carries the label, comparable papers that do not, and a record of each length that a paper states for its evaluated tasks.
This section describes the corpus, the codebook and its checks, the measures of length, and the analysis.

\subsection{Corpus}
\label{sec:corpus}

The sampling frame comes from the official arXiv metadata snapshot (\SnapshotRecords records, latest first version 17 December 2026).
We keep computer-science records first posted between 1 January 2025 and 17 December 2026 and search titles and abstracts for the label, with any hyphen or space between the two words (``long-horizon'', ``long horizon'', ``longer-horizon'').
\TitleAll records carry the label in the title and \WindowAny in the title or abstract.

A keyword screen on title and abstract sorts the title papers.
\TitleRobot name a robot term (robot, manipulation, humanoid, vision-language-action and similar).
\TitleLang name a language model or an agent and no robot term.
The remaining \TitleOther name neither; these are mostly papers on forecasting, video generation and physical simulation, where the horizon is a prediction length.
The titles of this last group were read, and \TitleRecovered that could involve a language model were added to the language group.
Four groups enter the study (Table~\ref{tab:groups}).

\begin{table}[t]
  \centering
  \small
  \begin{tabular}{@{}llrr@{}}
    \toprule
    Group & Definition & In frame & Coded \\
    \midrule
    Title & label in the title; language-model or agent terms, no robot term & \FrameT & \CodedT \\
    Robot & label in the title; robot terms & \TitleRobot & \CodedR \\
    Abstract only & ``agent'' in the title; label in the abstract, not in the title & \AgentFrameAbs & \CodedA \\
    No label & ``agent'' in the title; label in neither title nor abstract & \AgentFrameNone & \CodedN \\
    \bottomrule
  \end{tabular}
  \caption{Groups of papers. The title group is coded in full. The abstract-only and no-label groups are random samples from the \AgentFrameAll papers on language-model systems with ``agent'' in the title, drawn by half-year in proportion to the \AgentFrameTitle title papers of the whole window that also have ``agent'' in the title, so that the three groups share one time profile. The robot group is a random sample by half-year.}
  \label{tab:groups}
\end{table}

The title group is the object of the study, and it is a census of the screened records.
The coding shows what the screen lets through: \EligNotLmK of the \CodedT title papers evaluate a system without a language model and \EligNoEvalK report no evaluation.
The rule also gives robot terms priority, so robot papers that run language-model agents sit in the robot group; \RobotAgentTasks of the \CodedR coded robot papers evaluate multi-step tasks of such a system.
The other three groups are comparison groups.
Appendix~\ref{app:flow} gives the number of papers in each group by kind of evaluation.
The no-label group is the comparison group for RQ3: papers about agents, posted at the same times, that do not call their tasks long-horizon in title or abstract.
The abstract-only group sits between the two.
The robot group shows how an older research community uses the same label.

Full texts were retrieved for \TextAll papers: the whole title group and random draws of 100 robot, 400 abstract-only and 1{,}000 no-label papers, from which the coded samples of Table~\ref{tab:groups} were taken at random by half-year.
The texts come from the bulk copy of arXiv on Google Cloud Storage (\TextBulk papers) and, for the most recent papers, from arXiv itself (\TextArxiv papers).
We use the latest version available; for \TextOlder papers this is an earlier version than the latest one listed in the snapshot.
Each PDF is converted to text twice, in reading order and with the layout of tables kept.
The \RegSrcTotal papers that introduce the benchmarks most used by the title group were obtained and coded in the same way, to record what each benchmark's own paper states about the length of its tasks.

\subsection{Codebook}

Each paper is coded at three levels (the full codebook is summarised in Appendix~\ref{app:codebook}).

\paragraph{Paper.}
The \emph{kind of evaluation} has five values.
The first is multi-step task execution by a system driven by a language model: the system takes more than one action, tool call or turn per task instance.
The second is a long history: what is long is the interaction history the system is given, and the main measure scores answers about it.
The others are a single output per instance, no language model in the evaluated system, and no evaluation.
The \emph{definition} of the term has five levels: a numeric cutoff that separates long from not long; the size of the paper's own long tasks, stated without a cutoff; a number given in passing for long tasks in general; an explanation in words only; and none. A sixth value marks a full text in which the term does not occur.
The \emph{scale claim} is the largest size that the abstract or introduction attributes to long-horizon tasks.
Two further fields record whether the paper says that an episode \emph{fits the context window} of its model and whether \emph{results are broken down by task length}, with bins defined by the task.
The \emph{headline result} is, on the main benchmark, the success rate of the strongest system that is not the paper's contribution and, where there is one, of the paper's own method.

\paragraph{Benchmark.}
For each benchmark or task suite in the evaluation, the codebook records its name, whether the paper introduces it, and whether a sentence of the paper calls it long-horizon, calls it short-horizon or uses it as the short contrast, or neither.

\paragraph{Length.}
The third level holds every statement of how long the evaluated tasks of a benchmark are.
Each statement has a unit, a statistic and a referent.
The unit is steps or actions, tool calls, turns, model calls, subtasks, tokens, run time, human time, simulated time, low-level control steps or sessions.
The statistic is a mean, median, minimum, maximum, range, a typical or fixed value, a single example, a total, or a cap imposed by the evaluators.
The referent is the length the task \emph{requires} (a reference or oracle solution, a minimum, the number of subgoals), the length a system \emph{took}, a \emph{cap}, or the length of a \emph{history}.
Training schedules and the lengths of tasks in other papers are not recorded.
A field coded as not reported means that no statement was found in the text of the paper, appendix included.

\subsection{Coding procedure and checks}

For each paper a program first assembles the passages that the coding needs, each with its line number in the full text.
These are every passage that uses the label, every passage that puts a number next to a unit of length, a budget, a human-time or context statement, and all table and figure captions.
The paper is then coded under the codebook from these passages and from the parts of the full text they point to, typically the experimental setup, the benchmark statistics and the main results table.
The papers of the three comparison groups, all title papers of 2025 and a random half of the title papers of 2026 were coded first, in batches that mix the four groups at random; the other half of the 2026 title papers followed.
The group of a paper is not part of the coding material.

Two rules make the codes checkable.
Every recorded length, definition, size claim, context statement and result carries a verbatim passage of 15 to 300 characters.
Every number must occur in its passage as printed.
A program compares each passage with the paper's text, ignoring only spacing, line breaks and punctuation, and checks each number against its passage; a length whose passage or number fails the check is not used.
The codebook was revised once, after a trial on twelve papers, before the main coding began.

To measure how repeatable the codes are, \RelN of the papers coded in the first stage, drawn at random within groups, were coded a second time, independently and without access to the first codes.
The two codings assign the same kind of evaluation to \RelEligAgree\% of the papers (Cohen's $\kappa=$ \RelEligKappa; \citealp{cohen1960coefficient}) and the same level of definition to \RelDefAgree\% ($\kappa=$ \RelDefKappa).
They agree on whether a typical count of steps can be derived for a paper in \RelStatesStepsAgree\% of cases ($\kappa=$ \RelStatesStepsKappa) and on whether results are broken down by length in \RelSblAgree\% ($\kappa=$ \RelSblKappa).
Where both codings yield a typical count (\RelStepsN papers), the two values are identical in \RelStepsIdentical\% of cases and within a factor of two in \RelStepsWithinTwo\%, and they always rest on the same referent.
Among the fields with several values, agreement is lowest for the context window (\RelContextAgree\%, $\kappa=$ \RelContextKappa).
For the rare fields, both codings find the same \RelCutoffPosA cutoffs among \RelCutoffN papers and the same \RelHumanPosA statements of human time among \RelHumanN.
A required count is found for \RelReqPosA papers in the main coding and for \RelReqPosB in the second, \RelReqPosBoth of them the same, a positive agreement of \RelReqPosAgree\%.
Appendix~\ref{app:reliability} gives every field with its number of positive cases.

The passages for lengths are collected by rules that do not refer to the label: any number next to a unit of length, any budget, and every caption.
The counts come from the same places in labelled and unlabelled papers.
Among the agent papers with a count, \WhereNTableApp\% of the no-label papers and \WhereTTableApp\% of the title papers have at least one count taken from a table or an appendix, and \WhereNOnlyText\% and \WhereTOnlyText\% have counts from running text only.

Three sets of records carry particular weight in the results, and each was adjudicated against the full text after the main coding.
The first is the length records of the \AdjTailPapers papers with the largest counts, those with a typical count of 300 steps or more or a largest documented count of 1{,}000 or more.
In \AdjTailChanged of them the counted unit is a call issued by code that the agent writes, many of which follow from a single step of the agent; such counts belong to low-level operations and not to steps.
The second is the \AdjCutoffs papers coded as stating a numeric cutoff.
Each cutoff received a kind (a definition, the lower bound of a bin named long, or a rule that admits tasks to a benchmark), its comparison operator and its unit; \AdjCutoffsNot statements were not cutoffs and went to another level of definition, and the value of \AdjCutoffValue was corrected.
The third is the required counts of the \AdjNoLabelReq no-label papers that enter the comparison on required counts, all of which were confirmed.

For each of the \SrcN cutoffs, the passage around it was coded for where the number comes from.
The number can be taken from earlier work or from levels that a benchmark already has, or derived from the distribution of the paper's own tasks, as with quantiles.
It can also be tied to what a system can hold or do, or set by the authors themselves as a rule or a partition, with or without a stated reason.
The passages were coded twice, independently.
The two codings agree on the source for \SrcAgree\% of the cutoffs ($\kappa=$ \SrcKappa) and on whether a reason is given for \SrcReasonAgree\% ($\kappa=$ \SrcReasonKappa); the four disagreements were settled by re-reading the passages.

The label that a paper gives a benchmark (long-horizon, the short contrast, or neither) is coded from the paper's own sentences.
One analysis rests on benchmarks that carry both labels in different papers.
For these, a passage was located on each side in which the paper calls the benchmark long-horizon or sets it apart as short, shorter, bounded or mid-horizon, and each passage was checked against the text by the same program.
A benchmark counts as confirmed under both labels only with a checked passage on both sides.

\subsection{Measures of length}
\label{sec:measures}

All aggregation is done by program and not during coding, under the rules listed in Appendix~\ref{app:rules}.
Steps, actions, tool calls, turns and model calls are pooled into one family of interaction counts, which we call \emph{steps}.
One turn can contain several tool calls, so the comparison between groups is repeated among papers that count in a single unit.
Low-level operations and control steps, subtasks, tokens, run time, human time and sessions are separate families; time is converted to minutes.
Only lengths of whole evaluated tasks enter; caps, the lengths of histories that a system is given, lengths of training data, lengths of a part of a task and statements whose referent is unclear do not.

Within the steps family two referents are kept apart throughout.
The \emph{required count} of a benchmark is the number of steps in a reference, optimal or minimum solution.
The \emph{observed count} is the number of steps an evaluated system took.
For each referent, a benchmark's typical value is the first available of three figures.
The first is a central figure for the whole benchmark: a mean, median, typical or fixed value, or a total divided by its number of tasks, and for observed counts that of the paper's own system where there is one.
The second is the geometric midpoint of a range stated for the whole benchmark.
The third applies where a paper gives figures only for subsets such as bins or difficulty levels: the median over the subsets, leaving out subsets that the paper names short.
For a whole benchmark, a single example, a lone minimum and a lone maximum are never typical values.
A paper's value is the median, on the logarithmic scale, over its benchmarks, leaving out those that the paper itself calls short.

Four paper-level measures follow.
The \emph{required count} and the \emph{observed count} use one referent each.
The \emph{typical count} takes for each benchmark the required count where there is one and the observed count otherwise.
It is a paper-level summary of the interaction counts that a paper documents, derived by this study from the figures the paper prints.
Because sets that a paper names short are left out, it describes the tasks a paper puts forward as its evaluation and not every task it runs.
\StrictCenN of the \NCount title papers with a typical count keep one when only central figures printed for a whole benchmark are admitted, and \StrictMidN when stated ranges are admitted as well; the main results are repeated under these two stricter rules.
The \emph{largest documented count} is the largest figure of any kind, including maxima, range ends and single runs, over a paper's benchmarks; it shows the furthest scale for which a paper gives evidence.

\subsection{Results by task length}
\label{sec:sblmethod}

\SblCand papers (\SblCandTitle of the title group and \SblCandAbs of the abstract-only group) report results by task length for several systems.
For these the breakdown itself was extracted in a second step: the groups of tasks from the shortest to the longest, with their bounds where given, and the rate of each system in each group.
Rates were taken for the paper's own method, for baselines in the same table and, in papers without a method of their own, for the best evaluated models.
Only rates printed as numbers are used, each with the one table row or sentence that contains it, under the same checks.
\SblFlagged papers print such numbers; in \SblFailed the numbers appear only inside images and cannot be checked against the text, which leaves \SblFound.
Each of these was classed by its outcome and by its grouping variable.
The outcome is whole-task success in \SblPrimaryOutcome papers and a partial score, such as step accuracy, F1 or the share of tests passed, in \SblPartialN.
The grouping variable is the length of the task in steps or subgoals in \SblAxisLength papers; in the others it is human time, a named difficulty level, the length of a history, the size of an artefact or, in \SblAxisObserved papers, the number of steps that systems took.
The \SblPN papers with whole-task success grouped by task length form the primary panel.

All comparisons are paired within papers, between the shortest and the longest group.
The strongest baseline is the baseline with the highest mean over the groups, and the same rule selects among several configurations of a paper's method.
Advantages are measured in percentage points and in log-odds, with rates bounded at 0.5\% and 99.5\%.

\subsection{Analysis}

Shares and quantiles of the title group describe all \FrameT screened title papers.
Intervals are 95\% percentile intervals from 2{,}000 bootstrap resamples of papers within group and half-year (4{,}000 resamples of papers for the paired results by task length).
For the title group they express how much a figure depends on the particular papers posted in the window.
Two groups are compared by the probability that a paper drawn from the first reports a larger count than a paper drawn from the second, counting ties as one half.
This probability is 0.50 when the label carries no information about length and 1.00 when every labelled paper reports more steps than every unlabelled one.
The comparison is made among papers with ``agent'' in the title, the frame from which the two comparison groups were drawn.
Where the text speaks of labelled and unlabelled papers, it means the title group and the no-label group of this comparison.
A stratified version compares each no-label paper only with the title papers of its own setting and half-year and averages over the no-label papers.
To see at which lengths the label separates the groups, we also compare the shares of papers whose count reaches 10, 30, 100 and 300 steps, and repeat the comparison among the papers that reach ten steps.
These thresholds were chosen after the distributions had been seen, so what they show is exploratory.
Replacing each count by whether it reaches a threshold gives a probability of one half plus half the difference between the two shares; we report it to put the shares on the scale of the main comparison.

Three checks concern the standards.
The cutoff that a paper states in steps is compared with the same paper's typical count, by rank correlation and by their ratio: a boundary that holds across papers would be unrelated to the paper's own tasks.
The benchmarks that one paper uses as its short contrast are matched by name with the benchmarks that other papers call long-horizon.
The label comparison is repeated in three subsets.
The first is papers that introduce a benchmark of their own, which arrives without a label.
The second is title papers that explain the term by dependencies between steps and not by their number.
The third uses counts taken only from the benchmarks that a title paper itself calls long-horizon.
Change over time is the slope of a regression of the logarithm of the count on the posting date, with and without indicators for the setting.

\section{Results}
\label{sec:results}

Sections~\ref{sec:what} to~\ref{sec:howlong} describe what the label is attached to and how long the tasks are (RQ1).
Section~\ref{sec:definitions} turns to what the papers say ``long'' means (RQ2), and Sections~\ref{sec:longer} and~\ref{sec:local} to what the label supports (RQ3).
Sections~\ref{sec:benchmarks} to~\ref{sec:trend} cover the benchmarks, the results by task length and the change over time (RQ4), and Section~\ref{sec:robots} the same label in robot learning.

\subsection{What the label is attached to}
\label{sec:what}

Of the \CodedT title papers, \EligAgent\% (95\% interval \EligAgentLo--\EligAgentHi) evaluate multi-step task execution by a language-model system.
The other \EligNotAgent\%, \EligNotAgentK papers, do not.
In \EligHistory\% the system is asked about a long history: many sessions of conversation, a long video, a long agent trace.
\EligSingle\% score a single output per instance, such as a plan written in one response.
\EligNotLm\% evaluate a system without a language model, and \EligNoEval\% report no evaluation.
In the history papers the long thing is the input.
Where these papers state its size, the median history has \HistSessionsMed sessions (\HistSessionsN papers) or \HistTokensMed thousand tokens (\HistTokensN papers).

The rest of this section concerns the \NMulti title papers that evaluate multi-step tasks, unless stated otherwise.
They spread over many settings (Table~\ref{tab:domains}): the four largest are tool and API workflows, software engineering, games and simulated worlds, and search, each with \DomTopLo\% to \DomTopHi\% of the papers.
\TrainsModel\% train or fine-tune the model that acts as the agent, and \NewBenchPapers\% introduce a benchmark of their own.

\begin{table}[t]
  \centering
  \small
  \begin{tabular}{@{}lrrrr@{}}
    \toprule
    & & \multicolumn{3}{c}{Typical count of steps} \\
    \cmidrule(l){3-5}
    Setting & \% of papers & Median & Quartiles & Papers \\
    \midrule
Software engineering & 20 & 82 & 33--138 & 66 \\
Games and simulated worlds & 19 & 33 & 13--146 & 70 \\
Tool and API workflows & 18 & 16 & 7--30 & 67 \\
Search and deep research & 15 & 25 & 15--56 & 59 \\
Web and computer use & 8 & 22 & 12--42 & 37 \\
Data science and ML research & 6 & 37 & 23--270 & 19 \\
Other & 5 & 10 & 5--12 & 15 \\
Planning and reasoning & 4 & 29 & 10--133 & 17 \\
Multi-agent interaction & 2 & 136 & 34--6,476 & 8 \\
Dialogue and memory & 2 & 7 & 6--19 & 7 \\
Embodied and robots & 1 & 40 & 23--92 & 4 \\
    \bottomrule
  \end{tabular}
  \caption{Settings of the title papers that evaluate multi-step tasks, with the typical count of the papers that have one.}
  \label{tab:domains}
\end{table}

\subsection{Which lengths papers report}
\label{sec:reporting}

\begin{figure}[t]
  \centering
  \includegraphics[width=0.83\linewidth]{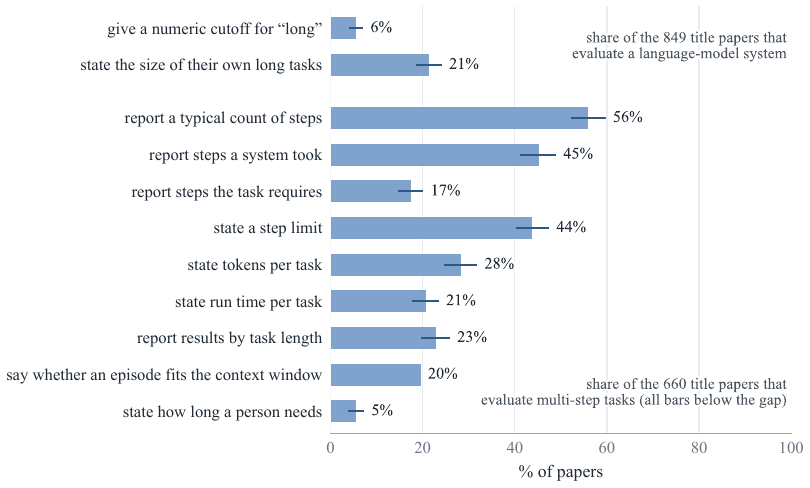}
  \caption{What title papers report. The first two bars are shares of the \NEvalLm title papers that evaluate a language-model system; the others are shares of the \NMulti that evaluate multi-step tasks. Lines are 95\% intervals; the context-window bar adds two coded values and carries none.}
  \label{fig:reporting}
\end{figure}

Figure~\ref{fig:reporting} summarises what the title papers report about length.
\RepAnyLength\% state some length of their evaluated tasks, in any unit, beyond a limit.
\RepCapOnly\% state only a limit, and \RepNothing\% state nothing.
For \RepCount\% (\NCount papers) a typical count of steps can be derived for at least one benchmark.
The two referents are unevenly covered: \RepCountObs\% give the steps a system took, \RepCountReq\% the steps a task requires, and \RepCountBoth\% both.
A further \NExampleOnly papers document a count only through a single run, a minimum or a maximum.
\RepStepCap\% state a step limit; the median limit is \CapStepsMed steps.
\RepHuman\% state how long a person needs.
\CtxStated\% say whether an episode fits the context window of the model; a further \CtxManaged\% compress or truncate history by design without saying whether it would otherwise overflow.

\subsection{How long the tasks are}
\label{sec:howlong}

Among the \NCount papers with a typical count, the median is \CntMed steps (95\% interval \CntMedLo--\CntMedHi).
A quarter of the papers report \CntQone steps or fewer and a quarter report \CntQthree or more.
The 5th percentile is \CntPfive steps and the 95th is \CntPninetyfive, a factor of \CntSpreadRatio, or \CntOrders orders of magnitude.
By band, \BandLtTen\% of the papers report fewer than 10 steps, \BandTenThirty\% report 10 to under 30, \BandThirtyHundred\% report 30 to under 100, \BandHundredThousand\% report 100 to under 1{,}000 and \BandGeThousand\% report 1{,}000 or more.
\BandLtThirty\% of the papers report fewer than 30 steps.
The median barely moves with the evidence admitted: it is \StrictMidMed steps over the \StrictMidN papers that keep a count when only whole-benchmark figures and ranges are admitted, and \StrictCenMed over the \StrictCenN that keep one under whole-benchmark central figures alone.

\begin{figure}[t]
  \centering
  \includegraphics[width=\linewidth]{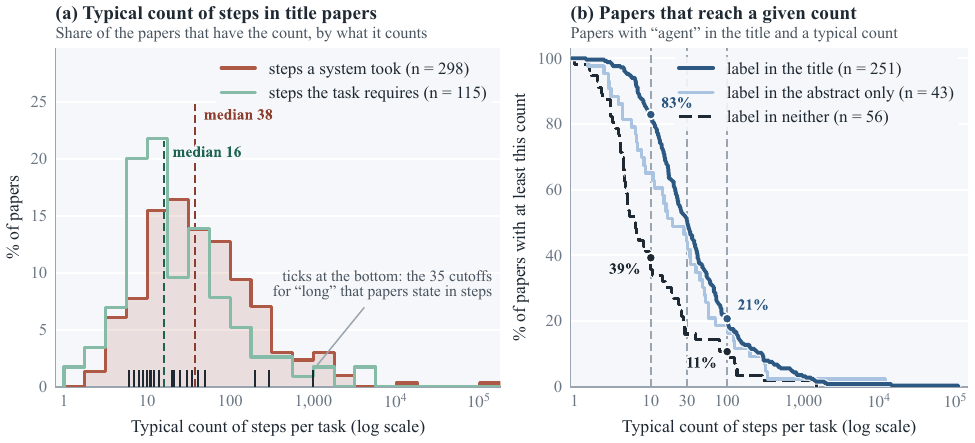}
  \caption{Counts of steps per task. (a) Title papers that evaluate multi-step tasks, by what the count refers to, with the median of each group. Ticks at the bottom mark the numeric cutoffs for ``long'' that papers state in steps. (b) Papers with ``agent'' in the title, by where the label appears: the share of papers whose typical count reaches a given number of steps. Dashed vertical lines mark 10, 30 and 100 steps, and the labelled points give the shares of title and no-label papers that reach 10 and 100 steps.}
  \label{fig:howlong}
\end{figure}

The two referents give different pictures (Figure~\ref{fig:howlong}a).
The steps a task requires have a median of \ReqMed over \NCountReq papers (quartiles \ReqQone--\ReqQthree), and \ReqBandLtTen\% of these papers state fewer than 10.
The steps a system took have a median of \ObsMed over \NCountObs papers (quartiles \ObsQone--\ObsQthree).
The typical count rests on observed steps alone for \AnyRefObservedShare\% of the papers.
The unit of the count matters less than the referent: papers that count steps or actions have a median of \UnitStepsMed (\UnitStepsN papers), those that count turns \UnitTurnsMed (\UnitTurnsN), tool calls \UnitToolMed (\UnitToolN) and model calls \UnitModelMed (\UnitModelN).

The largest count of any kind that a paper documents, maxima and single runs included, has a median of \FarMed steps over \NAnyCount papers (quartiles \FarQone--\FarQthree).
\FarBandGeHundred\% of these papers give evidence of a run or a task of 100 steps or more, and \FarBandGeThousand\% of 1{,}000 or more.

Length depends on the setting and on who is tested.
Among the large settings, software engineering papers report the largest counts (median \DomSoftwareMed steps) and tool-workflow papers the smallest (median \DomToolsMed steps; Table~\ref{tab:domains}).
Papers that train the agent model report smaller counts than papers that only prompt or scaffold existing models: a median of \StepsTrainMed steps against \StepsNoTrainMed, and a prompt-only paper reports the larger count in \AucTrain of pairings (\AucTrainLo--\AucTrainHi).
Papers that introduce a benchmark report larger counts than papers that use existing ones (median \StepsNewBenchMed against \StepsOldBenchMed steps).

Other units tell the same story of spread.
The \TimeN papers that state run time per task have a median of \TimeMed minutes, with a 10th percentile of \TimePten minutes and a 90th percentile of \TimePninetyHours hours; \TimeGeHour\% of them run for an hour or more.
The \TokN papers that state tokens per task have a median of \TokMedK thousand tokens, with a 10th percentile of \TokPtenK thousand and a 90th percentile of \TokPninetyM million.

Many papers without a count evaluate on established benchmarks, and a count can be assigned to them from outside.
The assigned value is the required count stated by the paper that introduces the benchmark or, failing that, the median reported by the other coded papers for benchmarks with at least three reports.
A leave-one-out test shows what the second source is worth: for the \FillLooN paper-benchmark pairs with a known count, the median of the other papers' reports is within a factor of two of the paper's own count in \FillLooWithinTwo\% of cases, with a median error of a factor of \FillLooFold.
The assignment raises the share of papers with a count from \RepCount\% to \FillCoverage\%.
The \FillOnlyN papers that receive a count only in this way have a median of \FillOnlyMed steps, and the median over all papers with a typical or assigned count is \FillMed.
\FillUnresolved papers use benchmarks for which no count is available from either source.

\subsection{What ``long'' is said to mean}
\label{sec:definitions}

Across the \NEvalLm title papers that evaluate a language-model system, \DefThreshold\% (\ThrAll papers) give a number that separates long from not long.
\DefOwnSize\% give the size of their own long tasks without a cutoff, for example by calling 50-step chains long-horizon operations.
\DefPassing\% attach a number to long-horizon tasks in general.
\DefGloss\% explain the term in words only.
Across all papers, the explanations most often invoke the number of steps (\DimSteps\%) or dependencies between steps and delayed consequences (\DimStructure\%).
\DimContext\% refer to the context window, \DimPersistence\% to persistence across sessions and \DimTime\% to time, so the papers do not all have the same property in mind.
\DefNone\% use the term without explaining it.
In all, \DefNoNumber\% of the papers never put a number on the word in their title.

The \ThrAll papers with a cutoff state it in three ways (Appendix~\ref{app:thresholds}).
\ThrKindDef define the term or attach a bound to it.
One defines a task as long-horizon if it requires a sequence of interdependent reasoning and action steps, ``e.g., > 10'' \citep{wan2025compass}; another defines a long-horizon business workflow as a chain of activities whose number is ``exceeding 200'' \citep{wang2026cosight}.
\ThrKindBin sort their tasks into bins and call one of them long or long-horizon, as in ``Tasks that demand more than 30 actions to complete'' \citep{liang2025structured}.
\ThrKindIncl state a rule that admits tasks to a benchmark, such as ``a minimum of 30 atomic actions'' \citep{zhu2026workflowgym}.
A bound attached to the term can also be a line against which tasks are checked afterwards: one benchmark admits tasks by the structure of the expert trajectory and then reports that 113 of its 114 tasks exceed ``the P2 threshold (20 tool calls)'' \citep{li2026weavebench}.

\ThrN of the cutoffs are in steps (ticks in Figure~\ref{fig:howlong}a).
The lowest printed bound is \ThrMin steps and the highest \ThrMax; the median is \ThrMed, and \ThrLeTen of the \ThrN are ten or lower.
\ThrStrictOps of the bounds are strict (``more than''), so the smallest count that qualifies as long runs from \ThrSmallMin to \ThrSmallMax steps, and for \ThrSmallLeTen of the \ThrN cutoffs it is ten or lower.
The spread is there within each kind: the \ThrDefN definitions run from \ThrDefMin to \ThrDefMax steps, the \ThrBinN bins named long start between \ThrBinMin and \ThrBinMax steps, and the \ThrInclN inclusion rules ask for between \ThrInclMin and \ThrInclMax.
Boundaries are also inherited without becoming common.
On ALFWorld, one paper takes its bins from earlier work and puts tasks of 5 to 7 actions in the medium bin \citep{ye2026travel}; another puts expert plans of 7 steps or more in the long bin \citep{rong2026sero}.
The remaining cutoffs are in time (\ThrTime papers), subtasks or stages (\ThrSubtasks), tokens (\ThrTokens) and other units (\ThrOther).

\subsection{An order, and no level}
\label{sec:longer}

The label supports a ranking by length.
Among papers with ``agent'' in the title that evaluate multi-step tasks and have a typical count, those with the label in the title have a median of \GradTCntMed steps, those with the label only in the abstract \GradACntMed, and those with the label in neither \GradNCntMed (Table~\ref{tab:gradient}).
A title paper reports a larger count than a no-label paper in \AucTN of pairings (\AucTNLo--\AucTNHi), and an abstract-only paper does so in \AucAN (\AucANLo--\AucANHi).
Title and abstract-only papers differ little (\AucTA, \AucTALo--\AucTAHi).
Mentions in the body carry no such signal: \NBodyWithShare\% of the no-label papers use the term somewhere in their text, and their typical count (median \NBodyStepsWith steps) matches that of the papers that never use it (\NBodyStepsWithout).

\begin{table}[t]
  \centering
  \small
  \begin{tabular}{@{}lrrrrr@{}}
    \toprule
    & & & \multicolumn{3}{c}{Typical count of steps} \\
    \cmidrule(l){4-6}
    Label appears & Coded & Multi-step tasks & Papers & Median & Quartiles \\
    \midrule
    In the title & \GradTCoded & \GradTMultiN & \GradTCntN & \GradTCntMed & \GradTCntQone--\GradTCntQthree \\
    In the abstract only & \GradACoded & \GradAMultiN & \GradACntN & \GradACntMed & \GradACntQone--\GradACntQthree \\
    In neither & \GradNCoded & \GradNMultiN & \GradNCntN & \GradNCntMed & \GradNCntQone--\GradNCntQthree \\
    \bottomrule
  \end{tabular}
  \caption{Papers with ``agent'' in the title, by where the label appears: coded papers, those that evaluate multi-step tasks, and those among them with a typical count of steps.}
  \label{tab:gradient}
\end{table}

The ranking holds under every measure of length (Table~\ref{tab:compare}).
It holds for the steps a task requires (\AucReqTN, \AucReqTNLo--\AucReqTNHi, on \AucReqTNNa title and \AucReqTNNb no-label papers), for the steps a system took (\AucObsTN, \AucObsTNLo--\AucObsTNHi) and for the largest documented count (\AucFarTN, \AucFarTNLo--\AucFarTNHi).
It holds without the counts that the study reconstructs: with only central figures printed for a whole benchmark, the probability is \StrictCenAuc (\StrictCenAucLo--\StrictCenAucHi) on \StrictCenAucNa title and \StrictCenAucNb no-label papers.
It holds within settings and half-years: when each no-label paper is compared only with the title papers of its own setting and half-year, the probability is \AucStratTN (\AucStratTNLo--\AucStratTNHi).
It holds among papers that count in a single unit, compared within that unit (\AucOneUnitTN, \AucOneUnitTNLo--\AucOneUnitTNHi), and when counts assigned from the benchmarks are added for papers without one (\FillAucTN, \FillAucTNLo--\FillAucTNHi).

\begin{table}[t]
  \centering
  \small
  \begin{tabular}{@{}lrrrrl@{}}
    \toprule
    & \multicolumn{2}{c}{Papers} & \multicolumn{2}{c}{Median steps} & \\
    \cmidrule(lr){2-3}\cmidrule(lr){4-5}
    Measure & Title & No label & Title & No label & Probability title is larger \\
    \midrule
Typical count & 251 & 56 & 30 & 6.3 & 0.76 [0.68, 0.83] \\
Required count & 64 & 15 & 20 & 5.0 & 0.80 [0.64, 0.93] \\
Observed count & 214 & 44 & 34 & 8.3 & 0.76 [0.68, 0.85] \\
Largest documented count & 273 & 62 & 53 & 11 & 0.75 [0.67, 0.82] \\
\midrule
Typical count from whole-benchmark figures and ranges only & 140 & 33 & 29 & 5.0 & 0.76 [0.66, 0.87] \\
Typical count from whole-benchmark central figures only & 123 & 31 & 30 & 5.0 & 0.77 [0.65, 0.88] \\
Typical count, same setting and half-year & 209 & 56 & -- & -- & 0.81 [0.72, 0.89] \\
Typical count, papers that count in one unit, same unit & 196 & 46 & -- & -- & 0.73 [0.64, 0.82] \\
Typical or assigned count & 348 & 66 & 26 & 8.3 & 0.74 [0.67, 0.81] \\
    \bottomrule
  \end{tabular}
  \caption{The label comparison under each measure of length, among papers with ``agent'' in the title that evaluate multi-step tasks. The last column is the probability that a title paper has the larger value than a no-label paper, with ties counted as one half and a 95\% interval. In the stratified rows each no-label paper is compared only with title papers of its own stratum.}
  \label{tab:compare}
\end{table}

Above the low end of the scale, the ranking does not come with a level (Figure~\ref{fig:howlong}b; Table~\ref{tab:exceed}).
\ExTenT\% of the title papers reach ten steps, against \ExTenN\% of the no-label papers, a difference of \ExTenDiff points (\ExTenDiffLo to \ExTenDiffHi).
At 30 steps the shares are \ExThirtyT\% and \ExThirtyN\%.
At 100 steps they are \ExHundredT\% and \ExHundredN\%, a difference of \ExHundredDiff points (\ExHundredDiffLo to \ExHundredDiffHi), and at 300 steps \ExThreeHundredT\% and \ExThreeHundredN\%.
Between ten and 100 steps the difference shrinks by \GapDrop points (\GapDropLo to \GapDropHi).
In relative terms a title paper remains about twice as likely to reach 100 steps, and most title papers do not reach it.
For the largest documented count the difference at 100 steps is \ExFarHundredDiff points (\ExFarHundredDiffLo to \ExFarHundredDiffHi).

The groups differ most at the low end of the scale: on the scale of the main comparison, the split at ten steps gives \BinTen (\BinTenLo--\BinTenHi), against \AucTN with the full counts; the splits at 30 and at 100 steps give \BinThirty and \BinHundred.
A split at one low boundary keeps most of the ordering.
Among the papers that reach ten steps (\AboveTenNa title and \AboveTenNb no-label papers), a title paper has the larger count in \AboveTen of pairings (\AboveTenLo--\AboveTenHi), an interval that includes no ordering as well as a moderate one.

Of the \ReaderTElig title papers in this comparison that evaluate multi-step tasks, \ReaderTGeTenShare\% show a typical count of ten steps or more, \ReaderTGeHundredShare\% show 100 or more and \ReaderTNoCountShare\% give no count.
Of the \ReaderNElig no-label papers, the shares are \ReaderNGeTenShare\%, \ReaderNGeHundredShare\% and \ReaderNNoCountShare\%.
Among papers that give a count, a reader can expect a labelled paper to reach ten steps.
The label says much less about whether its tasks take a hundred.

\begin{table}[t]
  \centering
  \small
  \begin{tabular}{@{}lrrrl@{}}
    \toprule
    & \multicolumn{3}{c}{Papers reaching the count (\%)} & \\
    \cmidrule(lr){2-4}
    & Title & Abstract only & No label & Title minus no label (points) \\
    \midrule
\multicolumn{5}{@{}l}{\emph{Typical count}} \\
\quad at least 10 steps & 83 & 65 & 39 & 44 [30, 57] \\
\quad at least 30 steps & 51 & 44 & 16 & 35 [23, 45] \\
\quad at least 100 steps & 21 & 19 & 11 & 10 [0, 19] \\
\quad at least 300 steps & 9 & 9 & 2 & 7 [2, 12] \\
\multicolumn{5}{@{}l}{\emph{Largest documented count}} \\
\quad at least 10 steps & 92 & 86 & 53 & 38 [26, 51] \\
\quad at least 30 steps & 67 & 59 & 34 & 33 [20, 45] \\
\quad at least 100 steps & 35 & 27 & 18 & 17 [6, 28] \\
\quad at least 300 steps & 16 & 14 & 3 & 13 [7, 18] \\
    \bottomrule
  \end{tabular}
  \caption{Shares of papers whose count of steps reaches a given level, among papers with ``agent'' in the title that evaluate multi-step tasks and have a count. The last column gives the difference between the title and the no-label group with a 95\% interval.}
  \label{tab:exceed}
\end{table}

\subsection{Standards for ``long'' are local}
\label{sec:local}

A level needs a standard that papers share.
Three results show that the standards in use belong to the paper: stated cutoffs follow the paper's own tasks, long and short are ordered within papers and overlap across them, and one benchmark carries both labels.

\paragraph{Cutoffs follow the paper's own tasks.}
The stated cutoffs do not agree (Section~\ref{sec:definitions}), and they move with the paper's own tasks.
\CutOwnN title papers with multi-step tasks state a cutoff in steps and have a typical count.
Across them the cutoff rises with the paper's own count, with a rank correlation of \CutOwnRho (95\% interval \CutOwnRhoLo to \CutOwnRhoHi).
The cutoffs span a factor of \CutOwnSpread, from \CutOwnCutMin to \CutOwnCutMax steps.
Divided by the paper's own typical count they have a median of \CutOwnRatioMed and quartiles of \CutOwnRatioQone and \CutOwnRatioQthree, and \CutOwnWithinTwo of the \CutOwnN lie within a factor of two of that count.
With the largest documented count in place of the typical one, the correlation is \CutFarRho (\CutFarRhoLo to \CutFarRhoHi; \CutFarN papers).
The number that separates long from not long is drawn through the tasks at hand.

Where a paper states a cutoff, the number is almost always its own.
Of the \SrcN cutoffs, \SrcEarlier take the boundary from earlier work, \SrcOwn derive it from the distribution of the paper's own tasks, \SrcSystem tie it to what a system can hold or do, and \SrcStip are set by the authors as a rule or a partition.
\SrcStipReason of these \SrcStip come with a reason, such as a minimum of 30 atomic actions ``to reflect realistic workflow complexity'' \citep{zhu2026workflowgym}; \SrcStipNoReason state none.
Some authors say outright that the standard is theirs.
One adds to its bins that the notion of short or long ``is only relative'' \citep{yu2026explorebench}; another that its bins ``describe length within each environment, rather than a common absolute action count across environments'' \citep{ye2026travel}.
An inherited boundary is local as well: the second of these papers takes its ALFWorld bins from earlier work, and another paper partitions the same benchmark differently (Section~\ref{sec:definitions}).

\paragraph{Order within papers, overlap across them.}
Across all coded groups, \WithinN papers report counts both for a set of tasks they call long-horizon and for a set they call short or use as the short contrast.
In all \WithinLarger the long set is the longer one, by a median factor of \WithinRatioMed.
Across papers the two labels overlap: the short sets reach \WithinShortMax steps and the long sets start at \WithinLongMin.
Take every benchmark with a count that some paper uses as its short contrast (\CrossShortN paper-benchmark pairs on \CrossShortSuites distinct suites, median \CrossShortMed steps) and every benchmark with a count that some paper calls long (\CrossLongN pairs on \CrossLongSuites suites, median \CrossLongMed steps).
The short one has the larger count in \CrossProb\% of pairings.
These pairings set different benchmarks against each other; the next result holds the benchmark fixed.

\paragraph{One benchmark, both labels.}
\BothShortSuites distinct benchmarks are the short contrast in at least one coded paper with multi-step tasks.
\BothAlsoLong of them are called long-horizon in another coded paper.
For \BothVerified of these, both labels were confirmed in explicit passages: SWE-bench Verified, GAIA, WebShop, Terminal-Bench 2.1, OSWorld-Verified, WebWalkerQA and ALFRED.
SWE-bench Verified is ``the representative of bounded and short-horizon coding tasks'' in a paper that sets it against four benchmarks it calls long-horizon \citep{li2026subagents}, and one of ``two long-horizon benchmarks'' in another paper \citep{sun2025folding}; \BothSweLong coded papers call it long-horizon.
OSWorld-Verified is ``a short-horizon benchmark'' in a paper whose main benchmark is OSWorld 2.0 \citep{yang2026stateact}, and a benchmark ``for long-horizon computer use in real desktop applications'' elsewhere \citep{wu2026structagent}.
GAIA and WebShop, which \BothGaiaLong and \BothWebshopLong coded papers call long-horizon, each appear as the shorter task next to other benchmarks in one paper.
The benchmark is the same in these papers; what changed is what it was set beside.

\paragraph{Other accounts of the ranking.}
Three accounts would produce the ranking of Section~\ref{sec:longer} without any judgment of length by the authors, and the data speak against each.
On the first, the label travels with a benchmark: authors who evaluate on a suite known as long-horizon repeat its name.
The benchmarks under both labels speak against a fixed name.
Among papers that introduce a benchmark of their own, which arrives without a label, a title paper has the larger count than a no-label paper in \SubNewAuc of pairings (\SubNewAucLo--\SubNewAucHi; \SubNewNa and \SubNewNb papers), against \SubOldAuc (\SubOldAucLo--\SubOldAucHi) among papers that use existing benchmarks only.
On the second, authors mean a property other than a count.
\DepOnlyN title papers explain the term by dependencies between steps and do not mention their number.
Those with a count have a median of \DepOnlyMed steps, and those with ``agent'' in the title rank above the no-label papers in \SubDepAuc of pairings (\SubDepAucLo--\SubDepAucHi; \SubDepNa and \SubDepNb papers).
On the third, the label in a title refers to something other than the evaluated tasks.
\CalledLongShare\% of the title papers with multi-step tasks call at least one evaluated benchmark long-horizon in the text, and \TitleComparative of the \CodedT titles use the comparative ``longer-horizon''.
With counts taken only from the benchmarks that the paper itself calls long-horizon, the comparison gives \SubCalledAuc (\SubCalledAucLo--\SubCalledAucHi; \SubCalledNa title papers).

\paragraph{Where the label separates papers.}
The stated cutoffs and the comparison of Section~\ref{sec:longer} point to the same low region of the scale.
Half of the cutoffs in steps lie between \PosCutQone and \PosCutQthree steps, with a median of \PosCutMed, and \PosCutSixThirty of the \PosCutN lie between 6 and 30.
Of the thresholds examined, ten steps is where the shares of labelled and unlabelled papers differ most.
The no-label papers have a median of \PosNMed steps, and \PosNBelowTen\% of them fall below ten steps, against \PosTBelowTen\% of the title papers.
A boundary inside a paper and the typical count of a paper are different quantities, and both place the separation near ten steps.
The labelled tasks are long next to agent tasks that ordinarily take a handful of steps.

\subsection{The benchmarks behind the label}
\label{sec:benchmarks}

\begin{figure}[t]
  \centering
  \includegraphics[width=0.86\linewidth]{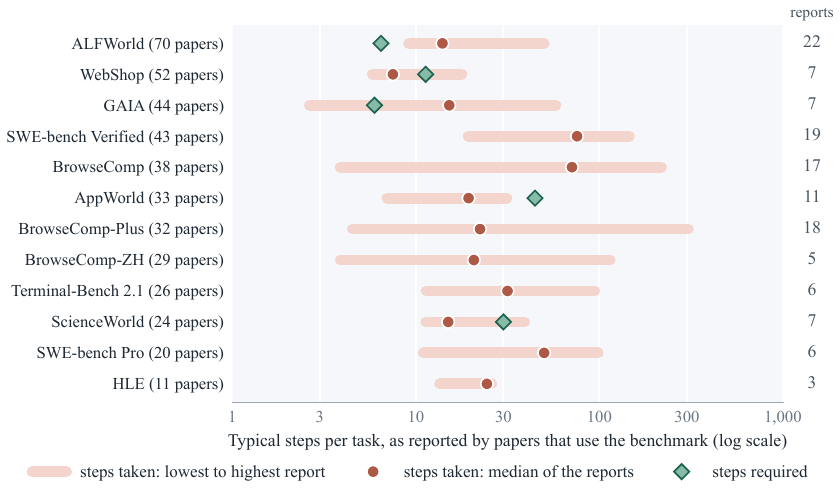}
  \caption{Typical steps per task reported for the benchmarks most used under the label, over the coded papers that report the steps a system took on the benchmark, with the number of reports at the right. Bars run from the lowest to the highest report, and dots mark the median. Diamonds show the steps required as stated by the paper that introduces the benchmark or, where it states none, the median over the papers that report a required count.}
  \label{fig:benchmarks}
\end{figure}

The title papers evaluate on \BenchDistinct distinct benchmarks and task suites, and \BenchOnceShare\% of these appear in one paper only.
A small set recurs (Table~\ref{tab:benchmarks}; Figure~\ref{fig:benchmarks}).
The two most used are ALFWorld \citep{shridhar2021alfworld} and WebShop \citep{yao2022webshop}, household and shopping tasks introduced in 2020 and 2022.
Most papers that use them call them long-horizon.
The papers that report the steps their systems took give a median of \BenchAlfworldMed for ALFWorld (\BenchAlfworldObsN reports) and \BenchWebshopMed for WebShop (\BenchWebshopObsN reports).
GAIA \citep{mialon2023gaia} and AppWorld \citep{trivedi2024appworld} are of the same order.
The browsing benchmark BrowseComp \citep{wei2025browsecomp} and the software benchmark SWE-bench \citep{jimenez2023swebench} in its Verified release have medians of \BenchBrowsecompMed and \BenchSweverifiedMed steps.
The steps taken on one benchmark vary with the system: over the \BenchRangeN benchmarks with at least five reports, the highest count exceeds the lowest by a median factor of \BenchRangeFactor.
Table~\ref{tab:benchmarks} shows the number of reports next to each range.
The benchmarks' own papers rarely settle the matter.
Of the \RegSrcTotal papers that introduce the most used benchmarks, \RegSrcRequired state how many steps their tasks require and \RegSrcHuman state how long a person needs.

\begin{table}[t]
  \centering
  \small
  \begin{tabular}{@{}lrrrrrll@{}}
    \toprule
    & & & \multicolumn{3}{c}{Steps taken} & & \\
    \cmidrule(lr){4-6}
    Benchmark & Papers & Called long (\%) & Median & Range & Reports & Steps required & Source paper states \\
    \midrule
ALFWorld & 70 & 80 & 14 & 9--50 & 22 & 6 (4) & -- \\
WebShop & 52 & 73 & 7 & 6--18 & 7 & -- & 11 steps \\
GAIA & 44 & 64 & 15 & 3--58 & 7 & 5 (3) & 6 steps \\
SWE-bench Verified & 43 & 63 & 76 & 19--146 & 19 & -- & -- \\
BrowseComp & 38 & 82 & 71 & 4--218 & 17 & -- & 2 h (person) \\
AppWorld & 33 & 73 & 19 & 7--31 & 11 & 42 (1) & 45 steps \\
BrowseComp-Plus & 32 & 88 & 22 & 5--306 & 18 & -- & -- \\
BrowseComp-ZH & 29 & 72 & 21 & 4--114 & 5 & -- & -- \\
Terminal-Bench 2.1 & 26 & 54 & 32 & 11--94 & 6 & -- & 5 h (person) \\
ScienceWorld & 24 & 79 & 15 & 11--39 & 7 & 30 (5) & -- \\
SWE-bench Pro & 20 & 50 & 50 & 11--98 & 6 & -- & -- \\
HotpotQA & 18 & 33 & 4 & 2--6 & 2 & -- & -- \\
xBench-DeepSearch & 18 & 61 & 43 & 19--68 & 2 & -- & -- \\
FRAMES & 15 & 20 & -- & -- & 0 & -- & -- \\
Terminal-Bench 2.0 & 15 & 47 & 102 & 45--158 & 2 & -- & 5 h (person) \\
    \bottomrule
  \end{tabular}
  \caption{The benchmarks most used by title papers that evaluate multi-step tasks. ``Called long'' is the share of those papers in which a sentence links the label to the benchmark. Steps taken and steps required are typical counts reported by all coded papers that use the benchmark, with the number of reports; for steps required the median is followed by the number of reports in parentheses. The last column gives what the paper introducing the benchmark states as required, in steps or else in the time a person needs; a dash means that it states neither.}
  \label{tab:benchmarks}
\end{table}

\subsection{Motivation, results by length, and success}
\label{sec:tests}

\paragraph{Sizes named in the motivation.}
\ScaleClaimAny\% of the papers attribute a size to long-horizon tasks in the abstract or introduction.
\ClaimHundredsN papers describe long-horizon tasks in general as taking hundreds of steps or more.
The \ClaimHundredsWithCount of them with a typical count have a median of \ClaimHundredsMed steps, and \ClaimHundredsReach have a typical count of 100 or more.
Counting evidence of any kind, \ClaimHundredsFarReach of the \ClaimHundredsWithAny papers that document a count document one of 100 steps or more.
The scale that motivates these papers lies above the scale they test.
\ClaimHoursN papers describe long-horizon work as lasting hours or days; \ClaimHoursTested of them state a run time, and \ClaimHoursReach of those reach one hour.

\begin{figure}[t]
  \centering
  \includegraphics[width=0.91\linewidth]{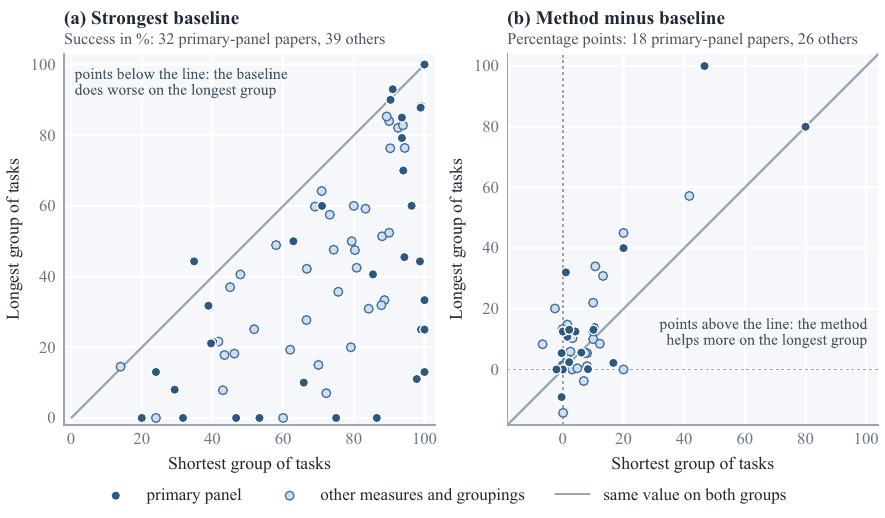}
  \caption{Results by task length, paired within papers. (a) Success of the strongest baseline on the shortest and on the longest group of tasks; points below the diagonal are papers in which the baseline does worse on the longest group. (b) Advantage of the paper's own method over that baseline, in percentage points, on the shortest and on the longest group; points above the diagonal are papers in which the method helps more on the longest group. Dark points are the primary panel, whole-task success grouped by the length of the task; pale points are the other measures and groupings.}
  \label{fig:bylength}
\end{figure}

\paragraph{Results by task length.}
A paper about long tasks can show in its own results what length does.
\SblAny\% of the papers break results down by task length with groups defined by the task, and \SblSeveral\% do so for more than one system.
Among the title and abstract-only papers, \SblFound print such results as numbers that can be checked, and \SblPN of them give whole-task success by the length of the task, the primary panel (Section~\ref{sec:sblmethod}).
Where the groups are bounded in steps (\SblLongFromN of the \SblFound papers), the longest group starts at a median of \SblLongFromMed steps, with a range from \SblLongFromMin to \SblLongFromMax.
Success is lower where tasks are longer (Figure~\ref{fig:bylength}a).
In the primary panel the strongest baseline does worse on the longest group than on the shortest in \SblPFallN of the \SblPBaseN papers that show one, with a median fall within a paper of \SblPDropMed points (\SblPDropLo--\SblPDropHi); among the title papers alone the count is \SblPTFallN of \SblPTBaseN.
The broader set, which adds partial scores and other grouping variables, agrees: the baseline does worse on the longest group in \SblFallN of \SblBaseN papers, with a median fall of \SblDropMed points (\SblDropLo--\SblDropHi).
A constant chance of failure at each step produces this pattern \citep{ord2025halflife}.

The papers' own methods tend to help more where tasks are longer (Figure~\ref{fig:bylength}b).
In the primary panel, \SblPGainN papers show both their own method and a baseline; the method's advantage is larger on the longest group in \SblPGainLargerN, smaller in \SblPGainSmallerN and equal in \SblPGainEqualN, with a median difference within a paper of \SblPGainDiff points (\SblPGainDiffLo--\SblPGainDiffHi).
In log-odds, which allow for the room left near the ceiling, the advantage is larger on the longest group in \SblPGainLargerLogitN papers, smaller in \SblPGainSmallerLogitN and equal in one.
In the broader set of \SblGainN papers the advantage is larger in \SblGainLargerN, smaller in \SblGainSmallerN and equal in \SblGainEqualN (median difference \SblGainDiff points, \SblGainDiffLo--\SblGainDiffHi).

\paragraph{Length and success.}
Across papers, the success of the reference system is only weakly related to the length of the benchmark.
For \HeadRefN papers the main benchmark is scored by a rate, and the strongest system that is not the paper's own contribution reaches a median of \HeadRefMed\% (quartiles \HeadRefQone--\HeadRefQthree).
\RefWholeN of these papers score whole-task success and have a typical count for that same benchmark.
Across them the rank correlation between success and count is \RefWholeRho (95\% interval \RefWholeLo to \RefWholeHi).
The median success of the reference system is \RefWholeLtTen\% where the benchmark takes fewer than 10 steps, \RefWholeTenThirty\% for 10 to under 30 steps, \RefWholeThirtyHundred\% for 30 to under 100 and \RefWholeGeHundred\% for 100 or more.
With every rate measure included (\RefStepsN papers) the correlation is \RefStepsRho.
The label is not associated with lower reference success.
Among papers with ``agent'' in the title that score whole-task success, the reference system reaches a median of \HeadWholeTMed\% in the title group and \HeadWholeNMed\% in the no-label group, and a title paper has the higher reference success in \AucHeadWholeTN of pairings (\AucHeadWholeTNLo--\AucHeadWholeTNHi).

\subsection{Change over the two years}
\label{sec:trend}

\begin{figure}[t]
  \centering
  \includegraphics[width=0.477\linewidth]{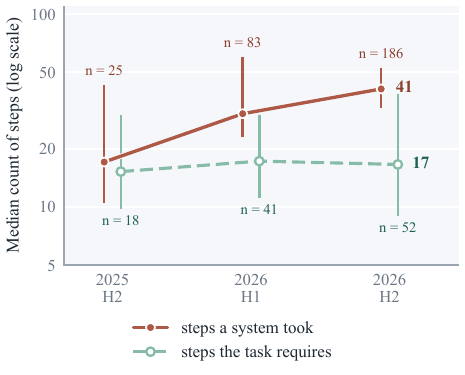}
  \caption{Median count of steps of title papers by half-year of first posting, for the steps a system took and for the steps a task requires, with 95\% intervals and the number of papers; the numbers at the right are the medians of the last half-year. The first half of 2025 has fewer than five papers in each series and is not shown.}
  \label{fig:trend}
\end{figure}

Typical counts grow.
The median rises from \CntMedYearTwentyFive steps for title papers posted in 2025 (\CntNYearTwentyFive papers) to \CntMedYearTwentySix steps for those posted in 2026 (\CntNYearTwentySix papers).
The fitted growth is a factor of \TrendFactor per year (\TrendLo--\TrendHi), and \TrendAdjFactor (\TrendAdjLo--\TrendAdjHi) when the setting is held fixed.
Observed counts increased, by a factor of \TrendObsFactor per year (\TrendObsLo--\TrendObsHi; \TrendObsN papers; Figure~\ref{fig:trend}).
The trend in required counts is less precisely estimated, at \TrendReqFactor (\TrendReqLo--\TrendReqHi; \TrendReqN papers); the median required count is \ReqMedYearTwentyFive steps in 2025 and \ReqMedYearTwentySix in 2026.
The ratio of the two annual factors is \TrendRatio (\TrendRatioLo--\TrendRatioHi), so the data do not show that one grows faster than the other.
The share of papers with a count does not rise: it is \RepCountTwentyFiveHtwo\% in the second half of 2025, \RepCountTwentySixHone\% in the first half of 2026 and \RepCountTwentySixHtwo\% in the second.

\subsection{The same label in robot learning}
\label{sec:robots}

The label is older in robot learning.
Of the \RobotCoded coded robot papers, \RobotNotLmShare\% evaluate a system without a language model.
The \RobotSubtasksN robot papers that state the number of subtasks or stages of their long-horizon tasks give a median of \RobotSubtasksMed (range \RobotSubtasksMin--\RobotSubtasksMax).
In these papers a long-horizon manipulation task is a chain of a handful of skills.

\section{Discussion}
\label{sec:discussion}

\subsection{What the label licenses}

Of the inferences of Table~\ref{tab:readings}, the label supports the first, a ranking (Table~\ref{tab:verdict}).
Papers that carry it have larger counts than comparable papers that do not, for required and for observed steps, within settings and half-years, under the strictest rule for which counts to admit, and among papers that build their own benchmarks.
A reader who knows the setting and the period of two agent papers, and that one of them has the label in its title, should expect that paper to report the longer tasks, and will be right in \AucStratTNPct\% of such pairs.
Disagreement about what the term means has not emptied it.

Above the low end of the scale, the label does not support a level.
\ExTenT\% of the labelled papers reach ten steps and \ExHundredT\% reach a hundred; the unlabelled papers stand at \ExTenN\% and \ExHundredN\%.
The label doubles the chance of a hundred-step task and leaves it at \ExHundredT\%.
Among papers that reach ten steps, the order of labelled and unlabelled papers is uncertain (\AboveTen, \AboveTenLo--\AboveTenHi).
The lengths under the label span a factor of \CntSpreadRatio between the 5th and the 95th percentile.

\begin{table}[t]
  \centering
  \small
  \begin{tabularx}{\linewidth}{@{}XXl@{}}
    \toprule
    Inference from the label & What the corpus shows & Supported \\
    \midrule
    The tasks are longer than those of a comparable paper without the label & the labelled paper has the larger count in \AucTNPct\% of pairings, and in \AucStratTNPct\% within setting and half-year & yes \\
    The tasks reach ten steps & \ExTenT\% of labelled papers with a count, \ExTenN\% of unlabelled ones & mostly \\
    The tasks reach a hundred steps & \ExHundredT\% of labelled papers with a count, \ExHundredN\% of unlabelled ones & no \\
    The tasks are long by a standard that other papers share & cutoffs from \ThrMin to \ThrMax steps that follow each paper's own tasks; \BothAlsoLong benchmarks under both labels & no \\
    A task requires the stated number of steps & \RepCountReq\% of the papers give a typical required count & rarely shown \\
    The results show what length does to a system & \SblAny\% of the papers break results down by task length & rarely shown \\
    \bottomrule
  \end{tabularx}
  \caption{What ``long-horizon'' in a title licenses. The first three rows concern papers with ``agent'' in the title that evaluate multi-step tasks and give a count; the fourth draws on the stated cutoffs and on the benchmarks of all coded papers; the last two give shares of the \NMulti title papers that evaluate multi-step tasks.}
  \label{tab:verdict}
\end{table}

The reason is that the papers share no standard.
Stated cutoffs in steps run from \ThrMin to \ThrMax and follow each paper's own tasks, \SrcEarlier of \SrcN cutoffs come from earlier work, and \BothAlsoLong benchmarks are long-horizon in one paper and the short contrast in another.
All \WithinN papers that give counts for both a long and a short set make the long one longer.
In these papers the word behaves as a relative adjective behaves in ordinary language \citep{kennedy2007vagueness}: it orders tasks against whatever stands beside them, and it fixes no length.
This is the pattern to expect when authors in one field judge length against sets of tasks that overlap: their labels line up in order, and they share no level.

The distinction matters because the label is used for claims of a level.
\ThrAll papers attach a cutoff to it, benchmarks are admitted by a minimum number of steps and compared by whether they support twelve hours of execution \citep{hu2026infrathon}, and \ClaimHundredsN papers motivate their work with tasks of hundreds of steps and \ClaimHoursN with hours or days.
Progress on long tasks is tracked in human time, where the frontier is estimated at up to 27 hours \citep{metr2026q4}; \RepHuman\% of the title papers with multi-step tasks state human time.
Two results under the label are therefore not made comparable by their titles.
A method that improves success on long-horizon tasks of 12 steps and a method that does so on tasks of 1{,}200 steps have shown different things, and the reader has to find the counts to tell them apart; \RepNoCount\% of the papers report no typical count.

Two further inferences need evidence that the label does not carry.
That a task requires a stated number of steps is a claim about the task, and \RepCountReq\% of the papers give a typical required count.
That a system fails because its tasks are long is a claim about results by length, and \SblAny\% of the papers break results down by task length.
In the primary panel, the strongest baseline does worse on the longest group than on the shortest in \SblPFallN of \SblPBaseN papers, and the papers' own methods more often help more there than less.
These breakdowns are the evidence that work on long tasks can offer, and most papers do not print them.

These results add to two lines of work.
Audits of evaluation vocabulary record that authors use a term for different things \citep{howcroft2020twenty,venkit2024audit,nigatu2024zeno}.
The comparison sample shows that this is one of three properties of a term, next to whether the term orders the work it is attached to and whether it supports an absolute claim, and that the three come apart.
For ``long-horizon'', agreement on the definition is weak, the ordering is substantial, and support for an absolute claim depends on the level asked for.
A call for a standard definition addresses the first property; a reader's question is usually about the second or the third.
Work on validity in the evaluation of language technology has examined metrics and benchmarks \citep{xiao2023evaluating,bean2025measuring}.
The vocabulary of titles is a further object for it, since papers are found and compared by these words, and one label can pass for one inference and fail for another.
The corpus also holds naturally occurring cases of authors making a contrast of degree explicit, in bins, definitions and admission rules, on which accounts of how a comparison class is chosen \citep{tessler2022warm} can draw.

The remedy is the measure phrase.
``A 200-step task'' needs no comparison class, once it is said what one step is and what the count belongs to.
Most of the ingredients are already in the papers: \RepAnyLength\% state some length.
What is missing is the habit of stating the same few quantities, with their referents, in one place.

\subsection{A horizon statement}
\label{sec:statement}

We propose that every evaluation of an agent state its horizon in one short paragraph or table row, with the fields of Table~\ref{tab:statement}.
The form follows datasheets for datasets \citep{gebru2021datasheets}, model cards \citep{mitchell2019model} and the evaluation sheets proposed for human evaluation of generated text \citep{howcroft2020twenty}: a short fixed list that makes an omission visible.
The fields follow the distinctions that mattered in the results.
The first two state the claim: what is called long, and relative to what.
A paper can call a task long for its number of steps, its duration or the dependence of late steps on early ones, and it can mean long next to a named shorter set or long by a number; ``unspecified'' is an admissible answer, and a visible one.
The other fields are measure phrases.
The unit of action comes first among them, because a count means nothing without it: one step can be one model call, one tool call or one line of a program that issues thousands of operations, and several agents can act at once.
The length a task requires is a property of the task under that unit and a stated criterion of success: a shortest solution fixes it, and a demonstration bounds it from above.
The length a system takes is a property of the system: across the papers that use one benchmark, the highest count exceeds the lowest by a median factor of \BenchRangeFactor.
Tokens and the context window say whether the system worked within what the model can hold or had to manage its history.
Time connects the evaluation to the human-time yardstick.
Limits say where the evaluation stopped counting.
A last field concerns the results and not the tasks: success broken down by required length, with groups defined by the task, shows whether a method helps where tasks are long.
A field that was not measured is stated as not measured.

\begin{table}[t]
  \centering
  \small
  \begin{tabularx}{\linewidth}{@{}lXXr@{}}
    \toprule
    Field & What to state & Closest quantity coded in this study & Stated today (\%) \\
    \midrule
    What is called long & The object of the label (a task, a history, a run) and the property meant (a number of steps, a duration, a dependence between steps) & an explanation of the term, in words or numbers & \StmtClaim \\
    Relative to what & The contrast intended: a numeric cutoff, a named shorter set, or unspecified & a numeric cutoff or a named short contrast & \StmtStandard \\
    \midrule
    Unit of action & What one step is, whether one step can issue several operations, and whether several agents act in parallel & not coded & -- \\
    Required length & Steps of a reference solution, median and maximum over tasks, saying whether the reference is a shortest solution or a demonstration & a typical required count of steps; any statement of required length & \RepCountReq\,/\,\RepRequired \\
    Observed effort & Steps the evaluated system took, for solved and for failed runs & a typical observed count of steps; any statement of length taken & \RepCountObs\,/\,\RepTaken \\
    Tokens and context & Tokens per task, the context window of the model, and whether episodes exceed it & tokens per task; whether an episode fits the window & \RepTokens\,/\,\CtxStated \\
    Time & Run time per task, and the time a skilled person needs where it can be measured & run time per task; human time & \RepAgentTime\,/\,\RepHuman \\
    Limits & Step, time and token limits, and the share of runs that end at a limit & a step limit & \RepStepCap \\
    \midrule
    Results by length & Success by required length, with groups defined by the task & results by task length, any grouping variable & \SblAny \\
    \bottomrule
  \end{tabularx}
  \caption{A horizon statement for agent evaluations. The third column names the coded quantity that comes closest to each field, and the last column gives the share of title papers evaluating multi-step tasks that state that quantity.}
  \label{tab:statement}
\end{table}

One evaluation in the corpus shows what the statement makes visible \citep{gao2025cubebench}.
Its long-horizon tasks are cube states that an optimal solver finishes in 8, 12, 16 or 20 moves; states of depth 1 to 4 are its short-horizon tasks.
A run is limited to 20 steps of the agent and 30 minutes, and in one step the agent can write code that issues many moves.
In one condition a model issues 438{,}194 moves on average and solves none of the long tasks.
Written as a horizon statement, the entry has nine lines.
What is called long: the task, by the number of moves an optimal solver needs.
Relative to what: states of depth 8 to 20 against states of depth 1 to 4.
Unit of action: one reasoning step, which can run code that issues many moves.
Required length: 8 to 20 moves of an optimal solver.
Observed effort: 438{,}194 moves on average, within at most 20 steps.
Tokens and context: reported as a total of 59.3 million tokens over all 160 configurations of the model, and not for this condition.
Time: a limit only; run time and human time are not reported.
Limits: 20 steps and 30 minutes.
Results by length: a pass rate of 0.75 on the short tasks and 0.00 on the long tasks in this condition.
The moves required and the moves issued differ by four orders of magnitude, and each count answers a different question.
A single ``length'' for this task would have to pick one of them.
The statement also keeps apart what was not measured and what was measured and not reported for the condition.

Benchmark builders hold much of it already: where a benchmark keeps reference solutions, their length gives the required length under the benchmark's own unit of action, exactly for shortest solutions and as an upper bound for demonstrations.
For reviewers it is a checklist of nine lines.
For readers it replaces an adjective with numbers that can be compared across papers and across years.

\subsection{Limitations and future work}
\label{sec:limitations}

The study describes arXiv, in the versions available in bulk on the snapshot date, and the label in its usual spellings; papers that call their tasks long-running or extended without using the label are part of the no-label group or outside the frame.
Other venues and other labels can be covered with the same procedure.

Lengths are taken as the papers state them.
\RepNoCount\% of the papers with multi-step tasks report no typical count of steps, and counts assigned from their benchmarks reach \FillCoverage\%; the comparison between labelled and unlabelled papers is a comparison among papers that report.
Required counts, the quantity that conceptual definitions call the horizon, are reported by \RepCountReq\% of the papers, so the comparison on required counts rests on \AucReqTNNb unlabelled papers.
A registry of required lengths per benchmark, built from the benchmarks' own reference solutions and saying for each whether it is a shortest solution or a demonstration, would give the papers that share a benchmark one reference length and is the natural next step.

Steps are not a common currency.
One step can be a click or the writing of a file, and the family of steps used here pools actions, tool calls, turns and model calls as the papers count them.
The comparisons between groups hold within units of count; converting steps, tokens, run time and human time into one another needs paired measurements on the same tasks, which few papers provide.

The coding is checked by rule at the level of passages and numbers, by an independent second coding and by adjudication of the records that carry the most weight.
Agreement between two codings under one procedure shows that the codes are repeatable.
The coding material does not name a paper's group, and its title and passages show whether the paper uses the label.

Results by task length come from the papers that print them, and their groups can differ in more than length.
The larger advantage of the methods on the longest groups rests on \SblPGainN papers in the primary panel and \SblGainN in the broader set, with intervals whose lower ends are at or close to zero.
A benchmark-level analysis with the same systems run on tasks of controlled length would test it directly, and would separate a failure that is specific to long dependencies from the compounding of a constant chance of failure per step.

Most of the stated cutoffs in steps are boundaries between bins, and a bin boundary lies inside the range of a paper's tasks by construction; whether definitions and admission rules follow the paper's own tasks as closely needs more papers that state them.
The corpus shows the standard an author used only where the paper states a cutoff or contrasts two sets, and it does not show how readers understand a title.
Both can be tested directly, as one audit of a term did when it added a survey of practitioners to its reading of the literature \citep{venkit2024audit}.
In a judgment study, researchers would say whether ``long-horizon'' fits one fixed task, of 20 actions with stated dependencies, shown next to tasks of 3 to 8 actions or next to tasks of 40 to 80.
A relative standard predicts more agreement in the first condition, and a shared boundary predicts no difference.
A second study would vary the wording of a title above an otherwise identical abstract and ask readers how many steps they expect.
Two of the \SrcN stated cutoffs are tied to what a system can hold or do.
Whether authors who state no cutoff call a task long when it is long for the system under test is a further question for such studies; that reading fits the smaller counts of papers that train their agent model.
Whether other labels built on a relative adjective, such as large, deep or complex, behave in the same way can be tested with the design used here.

\section{Conclusion}

Of the \NMulti papers with ``long-horizon'' in the title that evaluate multi-step tasks, \NCount give a typical count of steps; its median is \CntMed, with a factor of \CntSpreadRatio between the 5th and the 95th percentile.
Among agent papers with a count, the label tells a reader that the tasks are longer than those of a paper without it, in \AucTNPct\% of pairings.
It does not tell how long: \ExTenT\% of these labelled papers reach ten steps and \ExHundredT\% reach a hundred.
The papers share no standard for ``long'': \SrcEarlier of the \SrcN stated cutoffs come from earlier work, the cutoffs in steps follow each paper's own tasks, and \BothAlsoLong benchmarks are long-horizon in one paper and the short contrast in another.
A title with the label ranks a paper's tasks; it does not measure them.
A short horizon statement does: what is called long and relative to what, the unit of action, the length the task requires, the effort the system spent, tokens against the context window, time, the limits of the run, and success by required length.

\bibliographystyle{plainnat}
\bibliography{references}

\appendix
\section{Codebook}
\label{app:codebook}

Table~\ref{tab:codebook} lists the fields of the codebook.
Four rules apply to every field.
A passage is copied verbatim from the paper's text, 15 to 300 characters long, never paraphrased and never joined from two places.
A number is recorded as printed, with any scale word (thousand, million) recorded separately, and must occur in its passage.
Only the paper's own evaluation counts, so that training schedules, dataset sizes and the lengths of tasks in other work are not task lengths.
``Not reported'' is a valid answer.

\begin{table}[h]
  \centering
  \small
  \begin{tabularx}{\linewidth}{@{}lX@{}}
    \toprule
    Field & Values \\
    \midrule
    \multicolumn{2}{@{}l}{\emph{Paper}} \\
    Kind of evaluation & multi-step task execution; long history; single output; no language model; no evaluation \\
    Paper type & method; benchmark; method and benchmark; analysis; survey or position \\
    Setting & web and computer use; software; tools and APIs; search and research; data science and ML; games and simulated worlds; embodied and robots; dialogue and memory; planning and reasoning; multi-agent interaction; other \\
    Trains the agent model & yes; no \\
    Definition of the term & numeric cutoff; size of own tasks; number in passing; words only; none; term not used. Dimensions invoked: steps, time, context, structure, persistence, other \\
    Scale claim & the largest size attributed to long-horizon tasks in the abstract or introduction, and whether it refers to the paper's own tasks, to tasks in general or to other work \\
    Context window & episodes exceed it; episodes fit; history is managed by design; not stated \\
    Results by length & none; for one system; for several systems (bins defined by the task and the same for every system) \\
    Headline result & on the main benchmark, the success rate of the strongest system that is not the paper's contribution, and of the paper's own method \\
    \midrule
    \multicolumn{2}{@{}l}{\emph{Benchmark (one entry per benchmark or task suite)}} \\
    Name; new in this paper & as written; yes or no \\
    Label given by the paper & long-horizon; short-horizon or short contrast; neither \\
    \midrule
    \multicolumn{2}{@{}l}{\emph{Length (one entry per statement)}} \\
    Unit & steps or actions; tool calls; turns; model calls; subtasks; tokens; run time; human time; simulated time; control steps; sessions; other \\
    Statistic & mean; median; minimum; maximum; range; typical; fixed; single example; total; cap \\
    Referent & length required; length taken (own system, baseline, any); cap; history; unclear \\
    Scope & a whole task or a part of it; evaluated tasks or training data \\
    \bottomrule
  \end{tabularx}
  \caption{Fields of the codebook.}
  \label{tab:codebook}
\end{table}

\section{Rules for the measures of length}
\label{app:rules}

The measures of Section~\ref{sec:measures} are computed from the coded length statements by the following rules.
\begin{enumerate}
  \item A statement enters if its passage and its number pass the checks, if it concerns a whole evaluated task, and if its referent is the length required or the length taken. Caps, histories, training data, parts of a task and statements of unclear referent do not enter.
  \item Steps, actions, tool calls, turns and model calls are pooled into the family of steps, as each paper counts them. Calls or operations issued by a program inside one step of the agent, environment ticks and frames belong to the family of low-level operations.
  \item A mean, median, typical or fixed value is a central figure, and so is a total divided by the number of tasks or runs it covers. A range enters with the geometric mean of its ends. A minimum and a maximum are bounds; a single run is an example.
  \item For one referent, the typical value of a benchmark is the median of its central figures for the whole benchmark (for observed counts, of the paper's own system where it has one). Failing that, it is the midpoint of a range for the whole benchmark. Failing that, where figures are given only for subsets, it is the median over subsets; each subset enters with its central figure, its range midpoint or its stated bound, and subsets that the paper names short are left out. Bounds and examples for the whole benchmark give no typical value.
  \item The value of a paper is the median, on the logarithmic scale, of the typical values of its benchmarks, leaving out benchmarks that the paper calls short-horizon or uses as the short contrast.
  \item The typical count of a benchmark is its required count where there is one and its observed count otherwise. The two stricter rules of Table~\ref{tab:compare} admit only typical values that rest on whole-benchmark central figures, or on those and whole-benchmark ranges.
  \item The largest documented count of a paper is the largest figure of any kind, bounds, range ends and examples included, over the same benchmarks.
  \item Within a paper, the sets it calls long and the sets it calls short are each summarised by the median of their typical counts.
  \item An assigned count, used only where stated, is the required count in the paper that introduces the benchmark or, failing that, the median typical count of the other coded papers for benchmarks with at least three reports.
\end{enumerate}

\section{Papers by group}
\label{app:flow}

Table~\ref{tab:flow} gives, for each group, the size of the population, the number of coded papers, their kinds of evaluation and, for the papers with multi-step tasks, how many have a typical count of steps.

\begin{table}[h]
  \centering
  \small
  \setlength{\tabcolsep}{4.5pt}
  \begin{tabular}{@{}lrrrrrrrrrr@{}}
    \toprule
    & & & \multicolumn{5}{c}{Kind of evaluation} & \multicolumn{3}{c}{Count of steps} \\
    \cmidrule(lr){4-8}\cmidrule(l){9-11}
    Group & Population & Coded & Multi-step & History & Single & No LM & None & Typical & Required & Observed \\
    \midrule
Title & 915 & 915 & 660 & 138 & 51 & 53 & 13 & 369 & 115 & 298 \\
Robot & 392 & 59 & 28 & 2 & 0 & 29 & 0 & 10 & 7 & 5 \\
Abstract only & 1,021 & 120 & 87 & 21 & 2 & 5 & 5 & 43 & 12 & 34 \\
No label & 17,094 & 201 & 118 & 6 & 28 & 30 & 19 & 56 & 15 & 44 \\
    \bottomrule
  \end{tabular}
  \caption{Coded papers by group and kind of evaluation (multi-step task execution, long history, single output, no language model, no evaluation), and the papers with multi-step tasks that have a typical count of steps, a required count and an observed count.}
  \label{tab:flow}
\end{table}

\section{Stated cutoffs for ``long''}
\label{app:thresholds}

Table~\ref{tab:thresholds} lists the \ThrAll title papers that give a number separating long from not long, with the bound and its unit as the paper writes them and the kind of statement.
The kind is a definition of the term or a bound attached to it, the lower bound of a bin, level or condition that the paper names long, or a rule that admits tasks to a benchmark or test set.
Cutoffs in steps come first, then subtasks or stages, time, tokens and other units.
One paper is listed by its arXiv identifier.

{\small
\begin{longtable}{@{}p{0.31\linewidth}rp{0.34\linewidth}p{0.17\linewidth}@{}}
  \caption{Numeric cutoffs for ``long'' stated by title papers that evaluate a language-model system, ordered by unit and value.}\label{tab:thresholds}\\
  \toprule
  Paper & Cutoff & Unit as written & Kind \\
  \midrule
  \endfirsthead
  \toprule
  Paper & Cutoff & Unit as written & Kind \\
  \midrule
  \endhead
  \bottomrule
  \endfoot
\citet{zheng2025naturalgaia} & $\geq$ 6 & atomic interactions & inclusion rule \\
\citet{wang2026solarrl} & $\geq$ 6 & L (optimal path length) & bin named long \\
\citet{wang2026milestoneguided} & $>$ 7 & optimal trajectory length & bin named long \\
\citet{ye2026travel} & $>$ 7 & actions & bin named long \\
\citet{rong2026sero} & $\geq$ 7 & expert-plan length & bin named long \\
\citet{gao2025cubebench} & $\geq$ 8 & depth (optimal number of moves) & bin named long \\
\citet{shi2026alignment} & $=$ 8 & turns & bin named long \\
\citet{men2026the} & $\geq$ 9 & steps & bin named long \\
\citet{kang2025acon} & $\geq$ 10 & interaction steps & inclusion rule \\
\citet{wan2025compass} & $>$ 10 & reasoning and action steps & definition \\
\citet{wei2026longhorizon} & $\geq$ 10 & steps & definition \\
\citet{kim2026horizon} & $\geq$ 10 & goal distance (atomic actions) & bin named long \\
\citet{he2026vistahop} & $\geq$ 10 & evidence steps & bin named long \\
\citet{cai2026emberbench} & $>$ 10 & atomic actions & inclusion rule \\
\citet{hu2026latent} & $\geq$ 10 & nodes & inclusion rule \\
\citet{wei2026slate} & $\geq$ 10 & Steps & definition \\
\citet{he2026beyond} & $\geq$ 11 & steps & bin named long \\
\citet{suo2025longhorizon} & $\geq$ 12 & steps & bin named long \\
\citet{zhou2026stlite} & $\geq$ 14 & step & bin named long \\
\citet{singh2025fathomdeepresearch} & $>$ 20 & calls & definition \\
\citet{li2026weavebench} & $\geq$ 20 & tool calls & definition \\
\citet{min2026towards} & $\geq$ 20 & steps & bin named long \\
\citet{hu2026sam} & $\geq$ 21 & rounds & bin named long \\
\citet{li2026beyond} & $\geq$ 21 & actions & bin named long \\
\citet{liu2026planbenchxl} & $\geq$ 25 & turns & definition \\
\citet{liang2025structured} & $>$ 30 & actions & bin named long \\
\citet{zhu2026workflowgym} & $\geq$ 30 & atomic actions & inclusion rule \\
\citet{li2026pace} & $\geq$ 35 & actions & bin named long \\
\citet{nie2026state} & $\geq$ 41 & actions & bin named long \\
\citet{xu2026odysseyarena} & $\geq$ 50 & steps & bin named long \\
\citet{zhou2026learning} & $>$ 50 & steps & bin named long \\
\citet{yu2026explorebench} & $\geq$ 200 & length of the atomic-action sequence & bin named long \\
\citet{wang2026cosight} & $>$ 200 & activities & definition \\
\citet{xu2026memtrace} & $\geq$ 291 & Native responses & bin named long \\
\citet{zhang2026coupling} & $>$ 1,000 & trajectory length & inclusion rule \\
\citet{liu2026how} & $\geq$ 1 & later collaboration, decision, or state-transition stage & definition \\
\citet{lu2026clinenv} & $\geq$ 3 & stages & definition \\
\citet{zhuang2026agentrewind} & $\geq$ 4 & stages that run in sequence & inclusion rule \\
\citet{hayati2026kolab} & $\geq$ 1 & hour & inclusion rule \\
\citet{fan2026medclaw} & $\geq$ 10 & minutes & inclusion rule \\
\citet{hu2026infrathon} & $\geq$ 12 & hours & definition \\
\citet{khanal2026beyond} & $\geq$ 30 & min & bin named long \\
arXiv:2611.26157 & $\geq$ 100 & K tokens & definition \\
\citet{zhu2026safari} & $\geq$ 1 & scaling factor $\varsigma$ (token position of the fault / context length) & definition \\
\citet{wang2026prweaver} & $\geq$ 2 & attack-bearing PRs & definition \\
\citet{zhao2026longwebbench} & $>$ 3 & viewport heights & definition \\
\citet{zhao2026specbench} & $>$ 25 & K LOC & definition \\
\end{longtable}
}

\section{Agreement between two independent codings}
\label{app:reliability}

Table~\ref{tab:reliability} reports the agreement between the main coding and the independent second coding of \RelN papers, both as coded, before the adjudication of Section~\ref{sec:method}.
The first four fields are compared on all \RelN papers.
The definition fields are compared on the papers in which both codings find the term, and the fields below them on the papers that both codings classify as multi-step task execution.
For yes-or-no fields the table gives the number of positive cases in each coding and in both, and the positive agreement (twice the number found by both, divided by the sum of the two numbers), since agreement on a rare field rests on few cases.
Where both codings yield a typical count (\RelStepsN papers), the values are identical in \RelStepsIdentical\% and within a factor of two in \RelStepsWithinTwo\%; for the largest documented count (\RelFarN papers) the figures are \RelFarIdentical\% and \RelFarWithinTwo\%.
The two random halves of the 2026 title papers, coded at different times, also agree: \SplitAAgent\% and \SplitBAgent\% of their papers evaluate multi-step tasks, \SplitAStates\% and \SplitBStates\% of those have a typical count of steps, and the median typical counts are \SplitAMed and \SplitBMed steps.

\begin{table}[h]
  \centering
  \small
  \setlength{\tabcolsep}{4pt}
  \begin{tabular}{@{}p{0.36\linewidth}rrrrr@{}}
    \toprule
    & & \multicolumn{2}{c}{Positive cases} & & \\
    \cmidrule(lr){3-4}
    Field & Papers & main / second / both & agreement (\%) & Agreement (\%) & Cohen's $\kappa$ \\
    \midrule
Kind of evaluation (five values) & 72 & -- & -- & 99 & 0.96 \\
Paper type & 72 & -- & -- & 99 & 0.97 \\
Setting & 72 & -- & -- & 96 & 0.95 \\
Trains the agent model & 72 & -- & -- & 99 & 0.97 \\
Definition of the term (five levels) & 59 & -- & -- & 97 & 0.95 \\
Gives a numeric cutoff & 59 & 2 / 2 / 2 & 100 & 100 & 1.00 \\
Size named in the motivation: scope (four values) & 55 & -- & -- & 96 & 0.93 \\
States a length beyond a limit & 55 & 42 / 42 / 41 & 98 & 96 & 0.90 \\
A typical count of steps can be derived & 55 & 32 / 31 / 30 & 95 & 95 & 0.89 \\
A required count can be derived & 55 & 5 / 3 / 3 & 75 & 96 & 0.73 \\
An observed count can be derived & 55 & 28 / 28 / 27 & 96 & 96 & 0.93 \\
States a step limit & 55 & 24 / 25 / 24 & 98 & 98 & 0.96 \\
States human time & 55 & 3 / 3 / 3 & 100 & 100 & 1.00 \\
Reports results by task length & 55 & 5 / 6 / 5 & 91 & 98 & 0.90 \\
Context window (four values) & 55 & -- & -- & 85 & 0.77 \\
    \bottomrule
  \end{tabular}
  \caption{Agreement between two independent codings of the same papers.}
  \label{tab:reliability}
\end{table}

\end{document}